\documentclass{article} %
\usepackage{iclr2027_conference,times}

\usepackage{amsmath,amsfonts,bm}

\def\eqref#1{equation~\ref{#1}}

\def\1{\bm{1}}

\DeclareMathAlphabet{\mathsfit}{\encodingdefault}{\sfdefault}{m}{sl}
\SetMathAlphabet{\mathsfit}{bold}{\encodingdefault}{\sfdefault}{bx}{n}

\usepackage{graphicx}
\usepackage{hyperref}
\usepackage{url}
\usepackage{booktabs}
\usepackage{wrapfig}   %
\usepackage{needspace} %
\usepackage{colortbl}
\usepackage{multirow}
\definecolor{bg_llama}{RGB}{222, 235, 250}
\definecolor{bg_qwen}{RGB}{252, 232, 214}
\definecolor{upgreen}{RGB}{0, 150, 70}
\definecolor{downred}{RGB}{200, 30, 30}
\definecolor{ptcolor_new}{RGB}{13, 95, 252}
\newcommand{\mpt}[1]{{#1}}
\newenvironment{mptchanges}{}{}
\definecolor{crorange}{RGB}{230, 115, 0}
\newif\ifcrmark
\crmarkfalse
\newcommand{\cro}[1]{\ifcrmark{\color{crorange}#1}\else{#1}\fi}

\newcommand{\snasurl}{\mbox{\hypersetup{hidelinks}\url{https://ernie-research.github.io/SNAS/}}}
\newif\ifarxiv
\arxivtrue
\newcommand{\snaslogo}[1]{\includegraphics[height=#1]{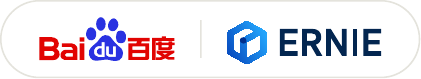}}
\makeatletter
\newcommand{\crnewbib}[1]{\@for\cr@k:=#1\do{\expandafter\gdef\csname cr@newbib@\cr@k\endcsname{}}}
\newcommand{\cr@bibcolor}[1]{\ifcrmark\@ifundefined{cr@newbib@#1}{\normalcolor}{\color{crorange}}\fi}
\AtBeginDocument{%
  \let\cr@orig@lbibitem\@lbibitem
  \def\@lbibitem[#1]#2{\cr@orig@lbibitem[#1]{#2}\cr@bibcolor{#2}\ignorespaces}%
}
\makeatother
\crnewbib{longfilter,longrope,dataengineering,nextlong,ruler,snapkv,lostinthemiddle,h2o,retrievalheads,slimpajama,messmer2025}

\IfFileExists{latexml.sty}{\usepackage{latexml}}{\newif\iflatexml}
\iflatexml
\usepackage{xcolor}
\else
\usepackage[most]{tcolorbox}
\fi
\definecolor{sntgt}{RGB}{200,30,30}    \definecolor{sntgtbg}{RGB}{255,226,226}
\definecolor{snevc}{RGB}{0,120,110}    \definecolor{snevbg}{RGB}{214,240,236}
\definecolor{sngray}{RGB}{150,150,150} \definecolor{sndark}{RGB}{60,60,60}
\definecolor{snverb}{RGB}{120,60,160}  \definecolor{snent}{RGB}{215,115,15}
\definecolor{snxref}{RGB}{0,135,70}    \definecolor{snstruct}{RGB}{140,85,35}
\definecolor{snpara}{RGB}{190,40,100}  \definecolor{sninf}{RGB}{40,90,170}
\definecolor{snform}{RGB}{100,125,20}
\newcommand{\sntw}[1]{\textcolor{sntgt}{\textbf{#1}}}
\newcommand{\sntok}[1]{{\setlength{\fboxsep}{1pt}\colorbox{sntgtbg}{\textcolor{sntgt}{\textbf{#1}}}}}
\newcommand{\snshared}[1]{\textcolor{snevc}{#1}}
\newcommand{\snev}[1]{{\setlength{\fboxsep}{1pt}\colorbox{snevbg}{\textcolor{snevc}{\textbf{#1}}}}}
\iflatexml
\newenvironment{needlebox}[5]{%
  \par\medskip\noindent
  \colorbox{#2}{\textcolor{white}{\textbf{\##1\ #3}}}\enspace
  \textbf{#4}\enspace #5\par\smallskip
}{\par\medskip}
\else
\newtcolorbox{needlebox}[5]{enhanced, breakable, colback=white, colframe=#2, boxrule=0.6pt, arc=1.5pt,
  left=4pt, right=4pt, top=3pt, bottom=3pt, fontupper=\small, fonttitle=\sffamily\small\bfseries, coltitle=white,
  colbacktitle=#2, title={\##1\ \ #3 \textperiodcentered\ #4\hfill #5}}
\fi

\title{\cro{Calibrating Long-Range Attention with\\ Semantic Needles for Long-Context\\ Pretraining Data Selection}}

\iflatexml
\author{Junhao Feng$^{*}$
\and Pengtao Ma$^{*}$
\and Suyu Zhang
\and Jinlin Yu$^{\S}$
\and Yakun Hu
\and Wanru Zhang
\and Runlong Li
\and Yi Liu$^{\dagger}$
\and Weichong Yin
\and Dianhai Yu}
\else
\author{%
\ifcrmark\color{crorange}\fi
Junhao Feng$^{*}$, Pengtao Ma$^{*}$, Suyu Zhang, Jinlin Yu$^{\S}$, Yakun Hu, Wanru Zhang,\\
\textbf{Runlong Li, Yi Liu$^{\dagger}$, Weichong Yin, Dianhai Yu}\\
\mdseries ERNIE Team, Baidu Inc.\\
\mdseries\texttt{\{fengjunhao,\enspace mapengtao,\enspace yujinlin,\enspace liuyi22\}@baidu.com}\\
\mdseries $^{*}$Equal contribution.\quad $^{\S}$Project Lead.\quad $^{\dagger}$Corresponding author.\\
\mdseries\textbf{Project page:} \snasurl
}
\fi

\iclrfinalcopy %
\begin{document}
\ifarxiv
  \AddToShipoutPictureFG*{\AtPageUpperLeft{\put(\LenToUnit{7in},\LenToUnit{-0.5in}){%
    \makebox[0pt][r]{\snaslogo{0.32in}}}}}
\fi

\iflatexml\begin{titlepage}\fi
\maketitle
\iflatexml
\begin{center}
ERNIE Team, Baidu Inc.\\
\texttt{\{fengjunhao,\enspace mapengtao,\enspace yujinlin,\enspace liuyi22\}@baidu.com}\\
$^{*}$Equal contribution.\quad $^{\S}$Project Lead.\quad $^{\dagger}$Corresponding author.\\
\textbf{Project page:} \snasurl
\end{center}
\fi

\begin{abstract}
Effective long-context training requires documents with meaningful
long-range dependencies, not merely long documents. Existing model-based
selectors broadly follow two approaches: prediction-based contrast and
attention-based measurement. Prediction-based selectors
can measure the contribution of distant context but are costly to apply across
a corpus, while attention-based selectors are more efficient yet often
aggregate over heads without identifying those responsive to useful distant
evidence. We propose SNAS (Semantic-Needle-guided Attention-based data
Selection), which uses prediction contrast on a small calibration corpus to
identify naturally occurring context-dependent target tokens and localize
their distant evidence intervals. SNAS then calibrates model-specific
attention heads by their enrichment over these intervals, without synthetic
probes or downstream-task labels. For corpus-wide selection, it scores each
document in a single forward pass using both distant-attention allocation and
retrieved-content signals from the calibrated heads. Across two scoring models
and three data domains, SNAS matches or numerically exceeds the strongest
baseline in overall score across all six settings. With the Llama-3.1-8B
scorer, SNAS achieves $1.8\times$ LongFilter's corpus-scoring throughput and
uses $44\%$ fewer GPU-hours; these measurements cover corpus scoring and
exclude the one-time calibration cost.

\end{abstract}
\iflatexml\end{titlepage}\fi

\section{INTRODUCTION}

Long-context capability underpins a model's performance on tasks such as cross-document reasoning, repository-level code, and long-document summarization, and depends substantially on the long-context data seen during pretraining. Yet such data is not useful merely by being long: recent work suggests that what matters is whether a document contains meaningful long-range dependencies, and much long-form text does not, since most tokens can be predicted from local context alone~\citep{longppl}. Selecting data that genuinely contains them is therefore a central challenge.

Existing model-based approaches to long-context data selection broadly fall into two families: prediction-based contrast and attention-based measurement. Prediction-based methods contrast next-token predictions across different context lengths. For example, LongFilter~\citep{longfilter} applies this at the document level via a token-level KL-divergence surrogate. These methods directly measure the contribution of distant context, but require multiple forward passes per document, making them costly at billion-token scale.

Attention-based methods instead estimate long-range dependencies directly from attention, and typically require only a single forward pass per document, avoiding the repeated passes that make prediction-based contrast costly. They usually define distant keys via a positional threshold and aggregate attention over many heads and query positions, as in LongAttn and LADM. LongAttn scores documents from first-layer attention between later queries and distant earlier keys~\citep{longattn}, while LADM aggregates attention between fixed-length spans across all heads and layers of a separately trained Long Attention Calculator~\citep{ladm}.

This efficiency, however, comes at the cost of a coarser selection signal that does not fully exploit long-range dependencies, owing to two main limitations. First, prior work shows that attention heads are functionally specialized: some handle copying, others retrieval, still others positional patterns~\citep{retrievalhead,inductionhead}. Aggregating over all heads can dilute the useful signal with heads that are not attuned to long-range dependencies. A few methods select data using specific heads, as in AIR and AttentionInfluence, which use retrieval heads for data selection~\citep{air,attentioninfluence}. However, these heads are found with synthetic, copy-oriented probes and capture surface matching, which need not reflect the semantic dependencies that link distant spans in natural text, a gap that QRHead also identifies in the inference setting~\citep{qrhead}. It therefore remains open how to identify heads that capture the distant evidence behind natural context-dependent predictions and use them for long-context data selection. Second, these selectors aggregate over broad query and key regions even though long-range signal is sparse on both sides: only a small subset of query positions benefits from distant context, and models often underuse the middle of long inputs~\citep{longppl,lostinthemiddle}, while attention over keys concentrates on a few positions, including initial sinks that carry little long-range information~\citep{h2o,snapkv,streamingllm}. They also score by attention mass alone, without accounting for what is retrieved from distant keys. We hypothesize that this retrieved-content signal can better distinguish useful long-range attention from attention that merely spreads mass.

We aim for an attention-based selector that retains single-pass efficiency while overcoming the limitations above to select data for stronger long-context performance. To this end we propose SNAS (Semantic-Needle-guided Attention-based data Selection), built on the \emph{semantic needle}: a naturally occurring token whose prediction substantially benefits from a distant evidence interval, unlike the synthetic target planted by needle-in-a-haystack probes. On a small calibration corpus, a long--short prediction contrast flags such target tokens, and SNAS localizes the evidence interval behind each, requiring no probes or labels. To select heads sensitive to genuine long-range dependencies, SNAS keeps those most enriched over the evidence intervals (addressing the first limitation). To score a document, SNAS uses one standard model forward pass and extracts attention and value statistics only from the calibrated heads, using a sparse set of query positions and their distant causal keys. It rates the document by how much attention the model allocates to distant keys and how much content that attention retrieves, not by attention mass alone (addressing the second limitation). Across both scoring models (Llama-3.1-8B %
and Qwen3-8B-Base) and three domains (Common Crawl, arXiv, and Books), SNAS matches the strongest prior selector's quality. With the Llama scorer, corpus-wide scoring is $1.8\times$ faster and uses $44\%$ fewer GPU-hours than LongFilter, excluding the one-time calibration cost. Overall, our main contributions are:

\quad \textbf{(1) } We introduce the \emph{semantic needle}, a naturally occurring target-token--evidence pair, and use it to calibrate model-specific attention heads whose attention is repeatedly enriched over the corresponding evidence intervals, without synthetic retrieval probes or downstream labels.

\quad \textbf{(2) } On these calibrated heads and a sparse set of query positions, SNAS scores each document in a single traversal, combining attention allocation to distant causal keys with the content retrieved from them, rather than scoring by attention mass alone.

\quad \textbf{(3) } Experiments across two scoring models (Llama-3.1-8B and Qwen3-8B-Base) and three domains (Common Crawl, arXiv, and Books) show that SNAS selects data of quality comparable to the strongest prior selector at substantially lower scoring cost, with ablations isolating the calibrated heads and the retrieved-content signal.

\section{RELATED WORK}

\textbf{Long-context training data selection.}
Beyond positional extension and continual-pretraining strategies~\citep{PI,yarn,longrope,dataengineering,prolong_train}, recent work increasingly targets long-context training data with useful long-range dependencies. LongWanjuan~\citep{longwanjuan} evaluates general long-text quality such as coherence and cohesion, while ProLong~\citep{prolong} and LongPPL~\citep{longppl} characterize dependencies through predictive changes. LongFilter~\citep{longfilter} further turns predictive contrast into a document selector. A complementary line scores long-range dependency from attention, including token-level distant attention in LongAttn~\citep{longattn} and span-level aggregation in LADM~\citep{ladm}. This leaves a gap between the direct predictive signals used to measure context utility and the scalable attention signals needed for corpus-scale selection.

\textbf{Specialized attention heads.}
Attention heads exhibit functional specialization: induction heads capture matching-and-copying patterns~\citep{inductionhead}, while long-context retrieval often concentrates in a small subset of retrieval heads~\citep{retrievalhead}. Subsequent work identifies heads using natural or query-conditioned retrieval signals~\citep{qrhead,retrievalheads} and applies capability-specific heads to data valuation~\citep{attentioninfluence,air}. However, existing head-identification methods are largely defined through synthetic retrieval probes or task-specific query--evidence relations rather than predictive dependencies naturally occurring in unlabeled long documents. Thus, how to identify attention heads that reliably capture such dependencies and leverage them for long-context data selection remains an open problem.

\section{METHODOLOGY}
\begin{figure}[t]
    \centering
    \includegraphics[width=\linewidth]{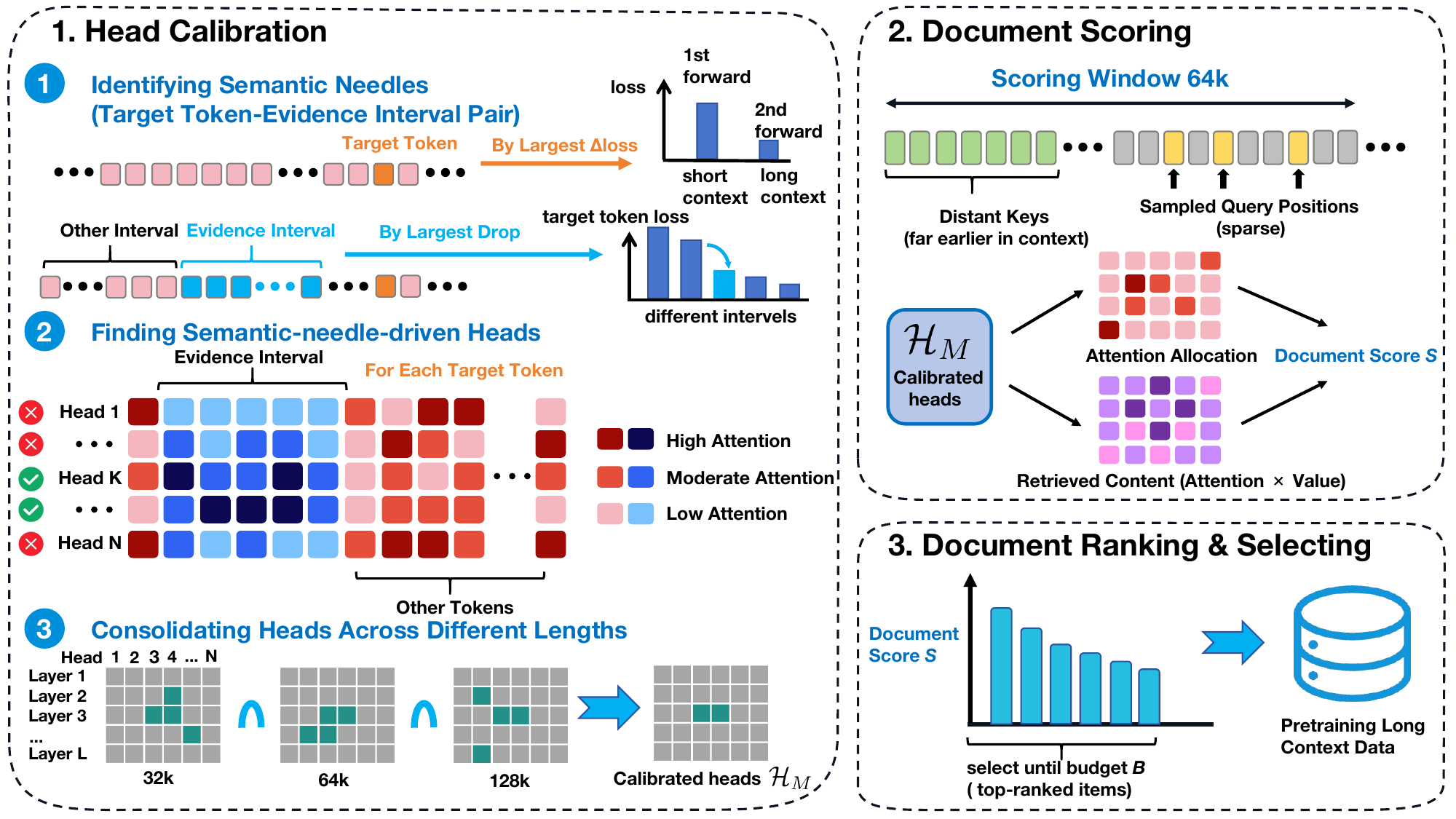}
    \caption{Overview of SNAS: (1) calibrate the semantic long-range
    dependency heads $\mathcal{H}_M$ from natural semantic needles; (2) one
    forward pass per document reads out distant attention ($a$) and retrieved
    content ($v$) at those heads; (3) rank-fuse them into a score $S$ and select
    under the budget $B$
    (Sections~\ref{sec:head-calibration}--\ref{sec:scoring}).}
    \label{fig:overview}
\end{figure}

SNAS follows a three-stage pipeline (Figure~\ref{fig:overview}). First, \emph{head calibration}: on a small calibration corpus, SNAS identifies model-specific heads that respond to naturally occurring long-range dependencies. Second, \emph{document scoring}: for each candidate document, it computes a long-range dependency score from these heads in a single forward pass. Third, \emph{ranking and selection}: it ranks documents by this score and keeps the top-ranked ones within the token budget.

\subsection{Problem Formulation}

Let $\mathcal{D}=\{d_i\}_{i=1}^{N}$ denote a pool of long documents.
Long-context data selection
methods assign each candidate document a scalar score
\begin{equation}
    s_i = S(d_i),
    \label{eq:generic-score}
\end{equation}
which induces a ranking over the candidate pool. A higher score indicates stronger long-range dependency.
Our goal is to select a subset
$\mathcal{S}\subseteq\mathcal{D}$ of high-scoring documents, up to a token budget
$B$, for continual pre-training.

SNAS instantiates this score on a model-specific set of semantic long-range dependency heads:
\begin{equation}
    s_i^{\mathrm{SNAS}}
    = G\!\left(
        \left\{\Phi(d_i;M,h)\right\}_{h\in\mathcal{H}_M}
      \right),
    \label{eq:SNAS-score}
\end{equation}
where $M$ is the scoring model, $\mathcal{H}_M$ the calibrated head set (Section~\ref{sec:head-calibration}), $\Phi(d_i;M,h)$ the attention-derived signals from head $h$ for $d_i$, and $G$ aggregates them into the document score (Section~\ref{sec:scoring}).

\subsection{Calibrating Semantic Long-Range Dependency Heads}
\label{sec:head-calibration}

\textbf{Semantic needles in natural text.}
Conventional needle-based probes insert a synthetic target at a known location
and test whether the model retrieves it. In contrast, we define a \emph{semantic needle} as a naturally
occurring target--evidence pair
\begin{equation}
    \mathcal{N}_t=(x_t,\mathcal{E}_t),
    \label{eq:semantic-needle}
\end{equation}
where $x_t$ is a target token whose prediction substantially improves when
distant context is available, and $\mathcal{E}_t$ is the main distance interval of the prior
context responsible for this improvement. \cro{Appendix~\ref{app:needle-examples} shows
examples found during calibration.}

\textbf{Context-dependent target tokens.}
Following LongPPL~\citep{longppl}, we contrast long- and short-context likelihoods to identify target tokens whose predictions depend on distant context. For a calibration document $x_{1:T}$ and a position $t$, let
\begin{align}
    \ell_{\mathrm{full}}(t)
        &= -\log p_M(x_t \mid x_{<t}), \\
    \ell_{\mathrm{short}}(t)
        &= -\log p_M(x_t \mid x_{t-L_s:t-1}),
\end{align}
where $L_s$ denotes the short context length. We retain $x_t$ as a
context-dependent target when
\begin{equation}
    \ell_{\mathrm{short}}(t)-\ell_{\mathrm{full}}(t)>\alpha
    \quad\text{and}\quad
    \ell_{\mathrm{full}}(t)<\beta,
    \label{eq:key-token}
\end{equation}
for thresholds $\alpha,\beta>0$. The first condition
requires the token's prediction to improve markedly with the full context, while
the second keeps it predictable once that context is given, discarding candidates
whose apparent gain reflects sheer difficulty rather than genuine long-range
dependence. Each $x_t$ provides the target
component of the semantic needle $\mathcal{N}_t$.

\textbf{Distant-evidence intervals.}
For each retained target $x_t$, we identify the distance interval of the prior
context that accounts for its predictive gain. Let $L_0=L_s<L_1<\cdots<L_K$ be a sequence of left-context
lengths, indexed by $k=0,\dots,K$ and starting from the
short-context window $L_s$, each reaching farther back from $x_t$ than the
previous one, and let
\begin{equation}
    c_t(L_k)=-\log p_M(x_t\mid x_{t-L_k:t-1}).
\end{equation}
We assign $x_t$ to the interval with the largest reduction in negative
log-likelihood,
\begin{equation}
    k_t=\arg\max_{0\leq k\leq K} \left[c_t(L_k)-c_t(L_{k+1})\right],
    \label{eq:evidence-band}
\end{equation}
and set the evidence interval $\mathcal{E}_t=[L_{k_t},L_{k_t+1})$ (with $L_{K+1}$
the full context length, so the last interval reaches the document start).
Geometric spacing gives a deliberately coarse, log-scale localization of the
evidence. Targets whose largest reduction falls below a minimum threshold are
discarded, and each retained $\mathcal{E}_t$ completes the semantic needle $\mathcal{N}_t$.
Since the ladder runs from $L_0=L_s$ to the full context, the interval-wise
reductions telescope to the long--short prediction gain of Eq.~(\ref{eq:key-token}).

\textbf{Semantic-needle-driven head scoring.}
Inspired by retrieval heads~\citep{retrievalhead}, to
identify heads important for long-range dependence, we relate the semantic
needle to attention in the same way: for each target token, we measure the overlap
between a head's attention distribution and its evidence interval $\mathcal{E}_t$. However, $\mathcal{E}_t$ is a distance interval, not a single token, so a head
with an intrinsic positional bias can score high on it by habit alone~\citep{voita2019,clark2019}.

To remove this bias, we score each head by how much its attention in $\mathcal{E}_t$
exceeds its own background profile, not by raw overlap. This profile is estimated
from a control set $\mathcal{C}_d$ of ordinary, positionally comparable non-target
positions in document $d$, needing no negative documents or task labels.

Let $A_h(t,j)$ be the attention weight from query $t$ to key $j$
for head $h$. To reduce the contribution of initial attention sinks, we exclude
the first 128 key positions, which remain in the softmax normalization.
For a distance interval $b$, let
$\mathcal{K}_t(b)=\{\,j : t-j\in b,\ j\geq 128\,\}$ be the set of non-sink keys
lying at distance $b$ from query $t$. Its attention mass and key count are
\begin{equation}
    m_h(t,b)=\sum_{j\in\mathcal{K}_t(b)}A_h(t,j),
    \qquad
    n_t(b)=\bigl|\mathcal{K}_t(b)\bigr|\mpt{.}%
\end{equation}
From the control set we estimate $P_{h,d}(b)$, head $h$'s per-key background
attention on distance interval $b$, averaged over the control positions in
document $d$:
\begin{equation}
    P_{h,d}(b)=\frac{\sum_{c\in\mathcal{C}_d}m_h(c,b)}
                    {\sum_{c\in\mathcal{C}_d}n_c(b)}.
\end{equation}
The enrichment of a head at a target $x_t$ compares its actual attention on
$\mathcal{E}_t$ with the mass expected under this background:
\begin{equation}
    e_h(t)=\log\frac{m_h(t,\mathcal{E}_t)}
                    {P_{h,d}(\mathcal{E}_t)\,n_t(\mathcal{E}_t)}\mpt{.}%
    \label{eq:head-enrichment}
\end{equation}
Writing $\mathcal{T}_d$ for the targets retained in document $d$ and
$\mathcal{D}_{\mathrm{cal}}$ for the calibration corpus, we average $e_h(t)$ over
the semantic needles of each document and then over documents, which gives head
$h$'s \emph{enrichment score}
\begin{equation}
    E_h=\frac{1}{\left|\mathcal{D}_{\mathrm{cal}}\right|}
         \sum_{d\in\mathcal{D}_{\mathrm{cal}}}
         \frac{1}{\left|\mathcal{T}_d\right|}
         \sum_{t\in\mathcal{T}_d}e_h(t),
    \label{eq:enrichment-score}
\end{equation}
 where two-stage averaging prevents documents with more targets from dominating the ranking.

\textbf{Multi-length head selection.}
To identify heads that capture long-range dependence robustly across scales
rather than at a single length, we repeat the calibration above independently at
32K, 64K, and 128K context lengths, each on its own length-matched corpus
$\mathcal{D}_{\mathrm{cal}}$. Within each tier, heads are
ranked by the enrichment score $E_h$ of Eq.~(\ref{eq:enrichment-score}) computed
on that corpus, and the top-$\kappa$ heads are retained. The final
model-specific head set $\mathcal{H}_M$ is their strict
intersection
\begin{equation}
    \mathcal{H}_M =
    \mathcal{H}^{32\mathrm{K}}_{M,\kappa}
    \cap \mathcal{H}^{64\mathrm{K}}_{M,\kappa}
    \cap \mathcal{H}^{128\mathrm{K}}_{M,\kappa}.
    \label{eq:head-intersection}
\end{equation}

\subsection{Document Scoring and Selection}
\label{sec:scoring}
We turn each document $d$ into a scalar
score in three steps: select query positions and their distant keys, compute two
document-level signals, then rank-fuse them. To keep scoring tractable on
large-scale long-document corpora, we compute this score on the first $64$K
tokens of each document and take this prefix as a
proxy for the whole document; shorter documents are scored in full.

\textbf{Query selection.}
Long-range dependence is sparse in both the query and the key dimension, so both
signals restrict attention to a sparse set of queries and their distant context
rather than aggregating over all positions. The query set $\mathcal{Q}$ consists
of $2048$ tokens at equal intervals, from token $4096$ to the end of the scoring
window; each signal reads its distant keys as specified below.

\textbf{Attention allocation ($a$).}
The first signal is based on LongAttn's long-range dependency
statistic~\citep{longattn}, computed on the calibrated heads $\mathcal{H}_M$ and
over the query positions in $\mathcal{Q}$. %
For each head $h$ it gives a proportion
$\bar{a}_h(d)$ of attention mass on long-distance context and the variance
$\sigma_h^2(d)$ of that allocation\mpt{, both computed as in LongAttn, including
the variance and the aggregation order}. We average each over $\mathcal{H}_M$ and,
since the two lie on different scales, min-max normalize each over the candidate
pool $\mathcal{D}$, giving pool-relative $\widetilde{a}(d)$ and
$\widetilde{\sigma^2}(d)$; the signal is
\begin{equation}
    a(d)=\widetilde{a}(d)-\tfrac12\,\widetilde{\sigma^2}(d).
\end{equation}
This rewards heads that consistently allocate substantial attention to distant
context while penalizing highly variable allocation.
\mpt{Unlike LongAttn, which uses Z-score (its Eq.~8), we use min-max
normalization. Appendix~\ref{app:zscore} compares the two.}

\textbf{Retrieved content ($v$).}
For each query $q\in\mathcal{Q}$ and head $h\in\mathcal{H}_M$, its \emph{distant}
keys are the positions more than $4096$ tokens before $q$. %
\mpt{The second signal is a proxy for the content that this distant attention
retrieves:} grouping the distant keys
into geometric distance bands $\{b\}$, we sum the norm of the value content
retrieved within each band and discount the initial-sink attention,
\begin{equation}
    r_h(q)=\Big(\sum_{b}\big\|\textstyle\sum_{j\in b}A_h(q,j)\,\mathbf{z}_j\big\|\Big)
           \big(1-\mathrm{sink}_h(q)\big),
\end{equation}
where $\mathbf{z}_j$ is the value vector at key $j$ and $\mathrm{sink}_h(q)$ is
the fraction of $q$'s distant attention that falls on the first key block (the
initial $512$ tokens). We reduce $r_h$ to a per-head document score by averaging
its top $1\%$ of queries, $u_h(d)=\operatorname{mean}_{q\in\mathcal{Q}_h^{1\%}}r_h(q)$,
and average over heads,
\begin{equation}
    v(d)=\frac{1}{|\mathcal{H}_M|}\sum_{h\in\mathcal{H}_M}u_h(d).
\end{equation}
Keeping each head's strongest queries reflects sparse long-range dependence within a document.

\textbf{Fusion and selection.}
Because $a(d)$ and $v(d)$ still lie on different scales, we combine them by rank
fusion over the candidate pool $\mathcal{D}$,
\begin{equation}
    S(d)=\operatorname{rank}\big(a(d)\big)+\operatorname{rank}\big(v(d)\big),
    \label{eq:doc-score}
\end{equation}
with $\operatorname{rank}(\cdot)\in(0,1]$ the normalized rank across $\mathcal{D}$.
We select whole documents in descending $S(d)$ order until the token budget $B$
is reached. A selected document contributes
all of its tokens to the budget. For documents longer than $64$K, we score only
the first $64$K tokens, using this window as a proxy for the whole document's
long-range quality.

\section{EXPERIMENTS}

\subsection{Experimental Setup}
\label{sec:setup}

\textbf{Head selection.}
We calibrate model-specific head sets for Llama-3.1-8B~\citep{llama3} and Qwen3-8B-Base~\citep{qwen3}, the latter extended beyond its native $32$K with YaRN~\citep{yarn}. Calibration uses Common Crawl, arXiv, and Books documents at $32$K/$64$K/$128$K ($\approx\!400/400/200$ retained, $\le\!48$ target tokens each). For target detection (Eq.~\ref{eq:key-token}) we set $L_s=4096$, $\alpha=\beta=2$, and drop targets whose largest per-band NLL reduction is under $1$ nat. The evidence ladder doubles across $\{4096,8192,16384,32768\}$ at $32$K/$64$K, adding $65536$ at $128$K, with an open final band to full context. For the background profile, attention is binned by doubling distance to the tier length, and up to $128$ control positions per document are drawn from $8$ position bins, excluding $\pm16$ tokens around each target (Eq.~\ref{eq:head-enrichment}). We keep the top $\kappa=50$ heads per tier by enrichment and take their strict three-tier intersection as $\mathcal{H}_M$ (Eq.~\ref{eq:head-intersection}).

\textbf{Data selection and CPT.}
Following LongFilter~\citep{longfilter}, we draw a ${\sim}10$B-token SlimPajama~\citep{slimpajama} candidate pool per domain\mpt{ (${\sim}30$B tokens in total, see Table~\ref{tab:pool-stats})}. Within each domain, all selectors use the same budget: each selects whole documents from its pool by descending score to $1.6$B tokens, then combines them with a shared $0.4$B-token set of same-domain short documents (${<}32$K) to form the same $2$B-token $8{:}2$ mixture. Selection and training deliberately use different models. Documents are scored with two backbones, Llama-3.1-8B and Qwen3-8B-Base, while every $2$B set is used to continually pre-train the same Llama-3-8B-Base. We extend the training context to $128$K with adjusted RoPE base frequency (ABF)~\citep{rope,abf,nextlong}. Before evaluation, all models are instruction-tuned on UltraChat-200K~\citep{ultrachat}, and we repeat the training over three seeds and report the mean. Full details are in Appendix~\ref{app:train-config}.

\textbf{Baselines and evaluation.}
We compare against the prediction-based LongFilter~\citep{longfilter} and the attention-based LongAttn~\citep{longattn} and LADM~\citep{ladm}. All baselines share the scoring backbone of SNAS. For LADM, we also report a variant with its separately trained attention calculator. \mpt{LongAttn uses the same min-max normalization as SNAS. Appendix~\ref{app:zscore} reports a version retrained with its original Z-score.} We evaluate on HELMET$^{*}$~\citep{helmet} at $32$K/$64$K/$128$K, RULER~\citep{ruler} from $4$K to $128$K, LongBench\,v2~\citep{longbenchv2}\mpt{ (LB\,v2)}, and MRCR-v2~\citep{mrcr}. HELMET$^{*}$ keeps representative rule-scored tasks and drops LLM-judged free-form tasks. RULER uses variable-tracking and word-extraction tasks, omitting NIAH and QA to avoid overlap with HELMET$^{*}$. Full details are in Appendix~\ref{app:eval-suites}.

\needspace{13\baselineskip}
\subsection{\texorpdfstring{\cro{The Calibrated Head Set}}{The Calibrated Head Set}}
\label{sec:heads}

\makeatletter\@afterindenttrue\makeatother
\begin{wrapfigure}{r}{0.46\textwidth}
\centering
\vspace{-1.4cm}
\includegraphics[width=\linewidth]{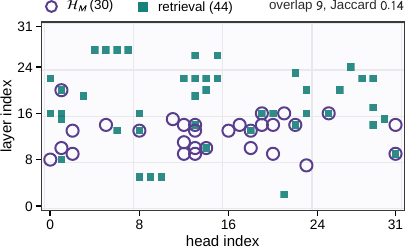}
\vspace{-0.5cm}
\caption{Llama-3.1-8B heads: $\mathcal{H}_M$ (violet circles) vs.\ retrieval heads (teal squares).}
\vspace{-0.4cm}
\label{fig:head-sets}
\end{wrapfigure}

\noindent{Before turning to downstream results, we first examine the calibrated head set.
For Llama-3.1-8B, the three-tier intersection retains only $30$ of $1024$
heads ($2.9\%$), with $27$ concentrated in layers L9--L16
(Figure~\ref{fig:head-sets}). The $44$ synthetic retrieval
heads~\citep{retrievalhead}, by contrast, spread more broadly across layers and
overlap $\mathcal{H}_M$ in only $9$ heads (Jaccard $0.14$). Semantic-needle
calibration thus identifies a related but distinct subset of
long-range attention heads.}

\subsection{Main Results}
\label{sec:main-results}
\begin{table*}[t]
\caption{\textbf{Main results.} \iflatexml Panels\else Column groups\fi{} indicate the scoring model used for
selection (\S\ref{sec:setup}); the last block averages over the three domains. Best
per column within each block in \textbf{bold}, second best \underline{underlined}. LADM$^{\dagger}$: LADM with its own
attention calculator. Means over three runs.}
\label{tab:main}
\vspace{2mm}
\centering
\setlength{\aboverulesep}{0.0pt}
\setlength{\belowrulesep}{0pt}
\renewcommand{\arraystretch}{1.15}
\iflatexml
\begin{tabular}{lccccc}
\toprule
\multicolumn{6}{c}{\cellcolor{bg_llama}\textbf{Scorer: Llama-3.1-8B}} \\
\textbf{Method} & HELMET$^{*}$ & LB\,v2 & RULER & MRCR-v2 & Ovr. \\
\midrule
\multicolumn{6}{c}{\textit{Common Crawl}} \\
\midrule
LongFilter & \textbf{65.40} & 25.30 & 74.57 & \textbf{19.90} & \underline{46.29} \\
LongAttn & 57.52 & 24.20 & \textbf{76.52} & 12.36 & 42.65 \\
LADM & \underline{65.02} & \underline{25.50} & 74.21 & 18.79 & 45.88 \\
LADM$^{\dagger}$ & 63.33 & 24.80 & \underline{76.16} & 17.28 & 45.39 \\
\rowcolor{gray!10}\textbf{SNAS (ours)} & 64.88 & \textbf{25.95} & 75.81 & \underline{19.65} & \textbf{46.57} \\
\midrule
\multicolumn{6}{c}{\textit{arXiv}} \\
\midrule
LongFilter & \textbf{64.54} & 25.95 & \textbf{74.04} & \textbf{10.15} & \underline{43.67} \\
LongAttn & 54.17 & 24.40 & 71.97 & 7.45 & 39.50 \\
LADM & 59.82 & \textbf{27.60} & \underline{73.80} & \underline{9.62} & 42.71 \\
LADM$^{\dagger}$ & 60.88 & \underline{27.10} & 72.91 & 7.55 & 42.11 \\
\rowcolor{gray!10}\textbf{SNAS (ours)} & \underline{64.47} & \textbf{27.60} & 73.60 & 9.43 & \textbf{43.77} \\
\midrule
\multicolumn{6}{c}{\textit{Books}} \\
\midrule
LongFilter & \underline{64.92} & \underline{27.15} & \textbf{76.09} & \underline{17.45} & \underline{46.40} \\
LongAttn & 64.63 & 25.80 & 74.07 & 15.95 & 45.12 \\
LADM & 64.65 & 25.40 & 75.33 & 16.32 & 45.43 \\
LADM$^{\dagger}$ & 62.43 & 24.60 & 74.74 & 13.52 & 43.82 \\
\rowcolor{gray!10}\textbf{SNAS (ours)} & \textbf{65.55} & \textbf{27.70} & \underline{76.05} & \textbf{19.03} & \textbf{47.08} \\
\midrule
\multicolumn{6}{c}{\textit{Average over the three domains}} \\
\midrule
LongFilter & \underline{64.95} & 26.13 & \underline{74.90} & \underline{15.83} & \underline{45.45} \\
LongAttn & 58.77 & 24.80 & 74.19 & 11.92 & 42.42 \\
LADM & 63.16 & \underline{26.17} & 74.45 & 14.91 & 44.67 \\
LADM$^{\dagger}$ & 62.21 & 25.50 & 74.60 & 12.78 & 43.77 \\
\rowcolor{gray!10}\textbf{SNAS (ours)} & \textbf{64.97} & \textbf{27.08} & \textbf{75.15} & \textbf{16.04} & \textbf{45.81} \\
\bottomrule
\end{tabular}
\par\medskip
\begin{tabular}{lccccc}
\toprule
\multicolumn{6}{c}{\cellcolor{bg_qwen}\textbf{Scorer: Qwen3-8B-Base}} \\
\textbf{Method} & HELMET$^{*}$ & LB\,v2 & RULER & MRCR-v2 & Ovr. \\
\midrule
\multicolumn{6}{c}{\textit{Common Crawl}} \\
\midrule
LongFilter & \textbf{65.05} & \underline{26.40} & 74.12 & \textbf{17.95} & \underline{45.88} \\
LongAttn & 61.65 & \underline{26.40} & \textbf{75.48} & 13.57 & 44.28 \\
LADM & 62.16 & 24.90 & \underline{74.79} & 16.38 & 44.56 \\
LADM$^{\dagger}$ & -- & -- & -- & -- & -- \\
\rowcolor{gray!10}\textbf{SNAS (ours)} & \underline{64.42} & \textbf{27.00} & 74.51 & \underline{17.92} & \textbf{45.96} \\
\midrule
\multicolumn{6}{c}{\textit{arXiv}} \\
\midrule
LongFilter & \textbf{65.07} & \underline{26.70} & 72.81 & \underline{7.68} & \underline{43.07} \\
LongAttn & 61.72 & \underline{26.70} & \underline{73.50} & \textbf{8.20} & 42.53 \\
LADM & 58.59 & 23.40 & 72.72 & 7.44 & 40.54 \\
LADM$^{\dagger}$ & -- & -- & -- & -- & -- \\
\rowcolor{gray!10}\textbf{SNAS (ours)} & \underline{64.93} & \textbf{27.30} & \textbf{75.40} & 7.08 & \textbf{43.68} \\
\midrule
\multicolumn{6}{c}{\textit{Books}} \\
\midrule
LongFilter & \underline{64.91} & \textbf{28.00} & 74.44 & \textbf{19.23} & \underline{46.65} \\
LongAttn & 64.30 & 25.90 & \underline{75.59} & \underline{17.87} & 45.92 \\
LADM & 63.83 & 24.90 & 74.66 & 15.76 & 44.79 \\
LADM$^{\dagger}$ & -- & -- & -- & -- & -- \\
\rowcolor{gray!10}\textbf{SNAS (ours)} & \textbf{65.33} & \underline{26.20} & \textbf{76.47} & \textbf{19.23} & \textbf{46.81} \\
\midrule
\multicolumn{6}{c}{\textit{Average over the three domains}} \\
\midrule
LongFilter & \textbf{65.01} & \textbf{27.03} & 73.79 & \textbf{14.95} & \underline{45.20} \\
LongAttn & 62.56 & 26.33 & \underline{74.86} & 13.21 & 44.24 \\
LADM & 61.53 & 24.40 & 74.06 & 13.19 & 43.30 \\
LADM$^{\dagger}$ & -- & -- & -- & -- & -- \\
\rowcolor{gray!10}\textbf{SNAS (ours)} & \underline{64.89} & \underline{26.83} & \textbf{75.46} & \underline{14.74} & \textbf{45.48} \\
\bottomrule
\end{tabular}
\else
\resizebox{\textwidth}{!}{%
\begin{tabular}{l *{10}{c}}
\toprule
\multirow{2}{*}{\textbf{Method}} &
\multicolumn{5}{c}{\cellcolor{bg_llama}\textbf{Scorer: Llama-3.1-8B}} &
\multicolumn{5}{c}{\cellcolor{bg_qwen}\textbf{Scorer: Qwen3-8B-Base}} \\
 & HELMET$^{*}$ & LB\,v2 & RULER & MRCR-v2 & Ovr. & HELMET$^{*}$ & LB\,v2 & RULER & MRCR-v2 & Ovr. \\
\midrule
\multicolumn{11}{c}{\textit{Common Crawl}} \\
\midrule
LongFilter         & \textbf{65.40} & 25.30 & 74.57 & \textbf{19.90} & \underline{46.29} & \textbf{65.05} & \underline{26.40} & 74.12 & \textbf{17.95} & \underline{45.88} \\
LongAttn           & 57.52 & 24.20 & \textbf{76.52} & 12.36 & 42.65 & 61.65 & \underline{26.40} & \textbf{75.48} & 13.57 & 44.28 \\
LADM               & \underline{65.02} & \underline{25.50} & 74.21 & 18.79 & 45.88 & 62.16 & 24.90 & \underline{74.79} & 16.38 & 44.56 \\
LADM$^{\dagger}$   & 63.33 & 24.80 & \underline{76.16} & 17.28 & 45.39 & -- & -- & -- & -- & -- \\
\rowcolor{gray!10}\textbf{SNAS (ours)} & 64.88 & \textbf{25.95} & 75.81 & \underline{19.65} & \textbf{46.57} & \underline{64.42} & \textbf{27.00} & 74.51 & \underline{17.92} & \textbf{45.96} \\
\midrule
\multicolumn{11}{c}{\textit{arXiv}} \\
\midrule
LongFilter         & \textbf{64.54} & 25.95 & \textbf{74.04} & \textbf{10.15} & \underline{43.67} & \textbf{65.07} & \underline{26.70} & 72.81 & \underline{7.68} & \underline{43.07} \\
LongAttn           & 54.17 & 24.40 & 71.97 & 7.45 & 39.50 & 61.72 & \underline{26.70} & \underline{73.50} & \textbf{8.20} & 42.53 \\
LADM               & 59.82 & \textbf{27.60} & \underline{73.80} & \underline{9.62} & 42.71 & 58.59 & 23.40 & 72.72 & 7.44 & 40.54 \\
LADM$^{\dagger}$   & 60.88 & \underline{27.10} & 72.91 & 7.55 & 42.11 & -- & -- & -- & -- & -- \\
\rowcolor{gray!10}\textbf{SNAS (ours)} & \underline{64.47} & \textbf{27.60} & 73.60 & 9.43 & \textbf{43.77} & \underline{64.93} & \textbf{27.30} & \textbf{75.40} & 7.08 & \textbf{43.68} \\
\midrule
\multicolumn{11}{c}{\textit{Books}} \\
\midrule
LongFilter         & \underline{64.92} & \underline{27.15} & \textbf{76.09} & \underline{17.45} & \underline{46.40} & \underline{64.91} & \textbf{28.00} & 74.44 & \textbf{19.23} & \underline{46.65} \\
LongAttn           & 64.63 & 25.80 & 74.07 & 15.95 & 45.12 & 64.30 & 25.90 & \underline{75.59} & \underline{17.87} & 45.92 \\
LADM               & 64.65 & 25.40 & 75.33 & 16.32 & 45.43 & 63.83 & 24.90 & 74.66 & 15.76 & 44.79 \\
LADM$^{\dagger}$   & 62.43 & 24.60 & 74.74 & 13.52 & 43.82 & -- & -- & -- & -- & -- \\
\rowcolor{gray!10}\textbf{SNAS (ours)} & \textbf{65.55} & \textbf{27.70} & \underline{76.05} & \textbf{19.03} & \textbf{47.08} & \textbf{65.33} & \underline{26.20} & \textbf{76.47} & \textbf{19.23} & \textbf{46.81} \\
\midrule
\multicolumn{11}{c}{\textit{Average over the three domains}} \\
\midrule
LongFilter         & \underline{64.95} & 26.13 & \underline{74.90} & \underline{15.83} & \underline{45.45} & \textbf{65.01} & \textbf{27.03} & 73.79 & \textbf{14.95} & \underline{45.20} \\
LongAttn           & 58.77 & 24.80 & 74.19 & 11.92 & 42.42 & 62.56 & 26.33 & \underline{74.86} & 13.21 & 44.24 \\
LADM               & 63.16 & \underline{26.17} & 74.45 & 14.91 & 44.67 & 61.53 & 24.40 & 74.06 & 13.19 & 43.30 \\
LADM$^{\dagger}$   & 62.21 & 25.50 & 74.60 & 12.78 & 43.77 & -- & -- & -- & -- & -- \\
\rowcolor{gray!10}\textbf{SNAS (ours)} & \textbf{64.97} & \textbf{27.08} & \textbf{75.15} & \textbf{16.04} & \textbf{45.81} & \underline{64.89} & \underline{26.83} & \textbf{75.46} & \underline{14.74} & \textbf{45.48} \\
\bottomrule

\vspace{-0.5cm}
\end{tabular}%
}
\fi
\end{table*}

\textbf{Overall performance.} Table~\ref{tab:main} shows that SNAS
matches or numerically exceeds the strongest baseline in Ovr.\ across all six
domain--scorer settings. With Llama-3.1-8B as the scorer, it scores $46.57$, $43.77$,
and $47.08$ on Common Crawl, arXiv, and Books, respectively, yielding
a three-domain mean of $45.81$ versus $45.45$ for LongFilter, the
strongest baseline. SNAS also has the numerically highest three-domain mean on each
of the four evaluation suites, though several margins are small. With
Qwen3-8B-Base as the scorer, it leads in all three domains and averages
$45.48$ Ovr.\ versus $45.20$ for LongFilter. Across both scoring models,
SNAS thus delivers selection quality on par with the strongest baseline,
with numerical leads in every evaluated domain.

\textbf{Domain-level results.} The largest Ovr.\ margin over LongFilter
occurs on Books with the Llama scorer ($47.08$ vs.\ $46.40$), where SNAS
also scores higher on MRCR-v2 ($19.03$ vs.\ $17.45$). With Qwen as the
scorer, SNAS leads on arXiv ($43.68$ vs.\ $43.07$), including higher
LB\,v2 and RULER scores, but trails LongFilter on HELMET$^{*}$ and
MRCR-v2 in that domain. These results support a claim of first-tier
selection quality, rather than a substantial accuracy advantage over
LongFilter; the controlled ablations below examine the contributions
of head selection and score fusion.
\mpt{To test whether this result holds for a larger trained model, we also train Qwen3-14B-Base in place of Llama-3-8B-Base. With the same Llama-3.1-8B scorer and Common Crawl pool, SNAS outperforms LongFilter by $0.59$ Ovr.\ ($51.01$ vs.\ $50.42$, Appendix~\ref{app:larger-model}), compared with $0.28$ for Llama-3-8B-Base. This suggests that the advantage of SNAS may grow with the size of the trained model.}

\subsection{\mpt{Scoring Efficiency}}
\label{sec:efficiency}

We measure corpus-wide scoring cost in terms of throughput and GPU-hours using the same Llama-3.1-8B scorer. Although SNAS, LongAttn, and LADM each require only one forward pass per document, they differ in the amount of attention information they process. LongAttn is fastest because it reads only first-layer attention. SNAS restricts extraction to calibrated heads and sampled queries. LADM is slowest because it recomputes sliding-window statistics across all layers and heads. LongFilter, in contrast, requires three forward passes per document.%

\iflatexml
\begin{table}

\centering
\normalsize
\setlength{\tabcolsep}{2pt}
\renewcommand{\arraystretch}{1.15}
\setlength{\abovecaptionskip}{0pt}
\caption{Scoring cost on Common Crawl. Ovr.\ is the three-domain mean.\mpt{ The baselines need no calibration.}}

\label{tab:efficiency}
\mpt{\textit{(a) Quality vs.\ scoring cost}}\\[1mm]
\begin{tabular}{lccc}
\toprule
Method & Ovr. & doc/s & GPU-h \\
\midrule
LongFilter           & 45.45 & 0.125 & 348.10 \\
LongAttn             & 42.42 & 0.484 & 90.10 \\
LADM                 & 44.67 & 0.064 & 678.60 \\
\textbf{SNAS (ours)} & \textbf{45.81} & 0.225 & 194.20 \\
\bottomrule
\end{tabular}

\begin{mptchanges}
\textit{(b) One-time calibration of SNAS}\\[1mm]
\begin{tabular}{lcccc}
\toprule
Length tier & 32K & 64K & 128K & Total \\
\midrule
GPU-h & 7.4 & 17.4 & 24.2 & \textbf{49.0} \\
\bottomrule
\end{tabular}
\end{mptchanges}

\end{table}
\else
\begin{wraptable}{r}{0.45\textwidth}
\vspace{0.01\baselineskip}
\centering
\normalsize
\setlength{\tabcolsep}{2pt}
\renewcommand{\arraystretch}{1.15}
\setlength{\abovecaptionskip}{0pt}
\caption{Scoring cost on Common Crawl. Ovr.\ is the three-domain mean.\mpt{ The baselines need no calibration.}}
\vspace{2mm}
\label{tab:efficiency}
\mpt{\textit{(a) Quality vs.\ scoring cost}}\\[1mm]
\begin{tabular*}{\linewidth}{@{\extracolsep{\fill}}lccc@{}}
\toprule
Method & Ovr. & doc/s & GPU-h \\
\midrule
LongFilter           & 45.45 & 0.125 & 348.10 \\
LongAttn             & 42.42 & 0.484 & 90.10 \\
LADM                 & 44.67 & 0.064 & 678.60 \\
\textbf{SNAS (ours)} & \textbf{45.81} & 0.225 & 194.20 \\
\bottomrule
\end{tabular*}

\vspace{4mm}
\begin{mptchanges}
\textit{(b) One-time calibration of SNAS}\\[1mm]
\begin{tabular*}{\linewidth}{@{\extracolsep{\fill}}lcccc@{}}
\toprule
Length tier & 32K & 64K & 128K & Total \\
\midrule
GPU-h & 7.4 & 17.4 & 24.2 & \textbf{49.0} \\
\bottomrule
\end{tabular*}
\end{mptchanges}
\vspace{-1.0\baselineskip}
\end{wraptable}
\fi
\leavevmode\mpt{Table~\ref{tab:efficiency}(a) reports scoring cost only. The one-time $49.0$ GPU-h head calibration of SNAS, which the baselines do not need, is counted separately below.} Against LongFilter, the closest baseline in quality ($45.45$ vs.\ $45.81$ Ovr.), SNAS reaches a comparable score while scoring $1.8\times$ faster with $44\%$ fewer GPU-hours. Against LongAttn, the fastest baseline, SNAS raises Ovr.\ from $42.42$ to $45.81$ at some cost in throughput. SNAS thus offers a favorable quality--efficiency trade-off for corpus-scale selection.%

\leavevmode\mpt{SNAS needs a one-time head calibration of $49.0$ GPU-hours on about $1{,}000$ documents (${\sim}65$M tokens), shared by all three domains (Table~\ref{tab:efficiency}b). Since SNAS saves $3.56$ GPU-seconds per document over LongFilter, this cost is recovered after about $50$K documents (${\sim}3.2$B tokens), and the saving grows linearly with corpus size. With calibration included, SNAS uses $30\%$ fewer GPU-hours than LongFilter on the $10$B-token Common Crawl pool and $40\%$ fewer over our $30$B tokens (Appendix~\ref{app:calib-cost}).}

\par\vspace{2mm}

\subsection{Ablations}

\begin{table}[!htbp]
\caption{Head-selection ablation on Common Crawl with Llama-3.1-8B. All
rows share the full SNAS scoring rule and the same budget.\mpt{ Same-layer random heads are drawn layer by layer from all heads of each layer, matching the per-layer head counts of $\mathcal{H}_M$ ($27$ of $30$ in L9--L16).} Best per column in \textbf{bold}.}
\vspace{2mm}
\label{tab:abl-heads}
\centering\small
\setlength{\tabcolsep}{3pt}
\begin{tabular}{lcccccc}
\toprule
Head set & Num.  Heads & HELMET$^{*}$ & LB\,v2 & RULER & MRCR-v2 & Ovr. \\
\midrule
Same-layer random heads & 30 & 63.99 & 25.10 & 73.59 & 15.76 & 44.61 \\
Retrieval heads      & 44 & 64.43 & \textbf{26.10} & 74.86 & 16.01 & 45.35 \\
First-layer heads    & 32 & 61.64 & 25.00 & \textbf{76.91} & 15.76 & 44.83 \\
\textbf{SNAS heads}  & 30 & \textbf{64.88} & 25.95 & 75.81 & \textbf{19.65} & \textbf{46.57} \\
\bottomrule
\end{tabular}
\end{table}

\textbf{Head selection.} Table~\ref{tab:abl-heads} isolates the role of head selection by replacing $\mathcal{H}_M$ with same-layer random, retrieval, or first-layer heads while keeping the SNAS scoring rule and data budget fixed. Under this controlled comparison, the calibrated SNAS heads achieve the highest overall performance ($46.57$ Ovr.), ahead of retrieval heads ($45.35$), while alternative head sets remain competitive on individual suites: retrieval heads are best on LB\,v2, and first-layer heads are best on RULER. The advantage of SNAS heads is most pronounced on MRCR-v2 ($19.65$ vs.\ $16.01$ for retrieval heads and $15.76$ for same-layer random and first-layer heads), which is consistent with our calibration objective: $\mathcal{H}_M$ is selected for enrichment on naturally occurring evidence intervals that improve token prediction, rather than for synthetic copy retrieval or layer identity alone. Together with the limited overlap between calibrated and retrieval heads (Section~\ref{sec:heads}), these results suggest that semantic-needle calibration identifies a partially overlapping but distinct subset of heads better suited to long-context data selection.

\begin{table}[!htbp]
\caption{Scoring ablation with $\mathcal{H}_M$ and the token budget fixed. \mpt{Each block compares scoring rules under one scorer and domain. ``Weighted value norm'' replaces $v$ with the plain attention-weighted value norm. Means over three seeds. Best per block in \textbf{bold}.}}
\vspace{2mm}
\label{tab:abl-score}
\centering\small
\begin{tabular}{lccccc}
\toprule
Scoring rule & HELMET$^{*}$ & LB\,v2 & RULER & MRCR-v2 & Ovr. \\
\midrule
\multicolumn{6}{c}{\textit{Llama-3.1-8B, Common Crawl}} \\
\midrule
$a$ only & 63.95 & \textbf{27.20} & 75.21 & 17.60 & 45.99 \\
\mpt{$a+{}$weighted value norm} & \mpt{64.52} & \mpt{25.60} & \mpt{75.51} & \mpt{18.92} & \mpt{46.14} \\
\textbf{$a+v$ (SNAS, full)}           & \textbf{64.88} & 25.95 & \textbf{75.81} & \textbf{19.65} & \textbf{46.57} \\
\midrule
\multicolumn{6}{c}{\mpt{\textit{Qwen3-8B-Base, Common Crawl}}} \\
\midrule
\mpt{$a$ only} & \mpt{63.90} & \mpt{25.50} & \mpt{\textbf{75.96}} & \mpt{17.57} & \mpt{45.73} \\
\mpt{\textbf{$a+v$ (SNAS, full)}} & \mpt{\textbf{64.42}} & \mpt{\textbf{27.00}} & \mpt{74.51} & \mpt{\textbf{17.92}} & \mpt{\textbf{45.96}} \\
\midrule
\multicolumn{6}{c}{\mpt{\textit{Llama-3.1-8B, Books}}} \\
\midrule
\mpt{$a$ only} & \mpt{64.50} & \mpt{26.00} & \mpt{74.87} & \mpt{\textbf{19.19}} & \mpt{46.14} \\
\mpt{\textbf{$a+v$ (SNAS, full)}} & \mpt{\textbf{65.55}} & \mpt{\textbf{27.70}} & \mpt{\textbf{76.05}} & \mpt{19.03} & \mpt{\textbf{47.08}} \\
\bottomrule
\end{tabular}
\end{table}

\textbf{Scoring variants.} Table~\ref{tab:abl-score} tests whether $v$ adds information beyond $a$, with $\mathcal{H}_M$ and the budget fixed. \mpt{We run the comparison with two scorers and two domains: Llama on Common Crawl, Qwen3 on Common Crawl, and Llama on Books.} On Common Crawl with the Llama scorer, adding $v$ raises Ovr.\ from $45.99$ to $46.57$, with the largest gain on MRCR-v2 ($17.60$ to $19.65$). \mpt{In the other two blocks, $a+v$ is also above $a$ alone, by $0.23$ with the Qwen3 scorer on Common Crawl and by $0.94$ with Llama on Books. Although $a$ alone leads on some individual suites, $a+v$ has the highest Ovr.\ in all three blocks, so we retain it. Since $v$ is built from attention-weighted value vectors, this gain might come from value magnitude alone. To check this, we replace $v$ with the plain attention-weighted value norm in the Llama/Common Crawl block, which gives only $46.14$. The value norm thus accounts for only a small part of the gain (Appendix~\ref{app:v-components}). This is consistent with the design of $v$: $a$ sums attention \emph{mass} on distant context, while $v$ measures the \emph{content} that the most strongly attending queries retrieve from it. }

\subsection{Robustness to Document Length}

Because selection scores can correlate with length, differences between methods could reflect the length of the documents they select rather than their long-range dependencies. We therefore build a fixed-length Common Crawl pool by truncating documents of at least $64$K to exactly $64$K.
SNAS still leads at $44.48$ Ovr., compared with $44.06$ for LongAttn and $43.71$ for LongFilter (Table~\ref{tab:length}), underscoring the strength of its calibrated, content-aware scoring even in this stricter comparison. Under fixed length, LongAttn is the only method whose score rises (from $42.65$ to $44.06$ Ovr.\ on Common Crawl, Table~\ref{tab:main}), while every other selector drops. This suggests that LongAttn's length-normalized rule is better suited to scoring uniformly long inputs than to selecting a top-scoring subset from a variable-length pool.

\begin{table}[!htbp]
\caption{Fixed-length $64$K comparison on Common Crawl with Llama-3.1-8B.}
\vspace{2mm}
\label{tab:length}
\centering\small
\begin{tabular}{lccccc}
\toprule
Method & HELMET$^{*}$ & LB\,v2 & RULER & MRCR-v2 & Ovr. \\
\midrule
LongFilter            & 60.99 & \textbf{24.60} & 75.85 & 13.41 & 43.71 \\
LongAttn              & \textbf{61.72} & 24.20 & 77.17 & 13.16 & 44.06 \\
LADM                  & 60.80 & 24.20 & 74.40 & 14.96 & 43.59\\
\textbf{SNAS (ours)} & 61.06 & \textbf{24.60} & \textbf{77.20} & \textbf{15.05} & \textbf{44.48} \\
\bottomrule
\end{tabular}
\end{table}

\subsection{Head Stability and Generality}
\label{sec:generality}

\vspace{-1.5\baselineskip}

\leavevmode
\iflatexml
\begin{table}

\centering
\normalsize
\setlength{\tabcolsep}{2pt}
\renewcommand{\arraystretch}{1.15}
\caption{Head-set stability across disjoint splits.}

\label{tab:stability}
\begin{tabular}{lcccc}
\toprule
Scorer & $32$K & $64$K & $128$K & $\mathcal{H}_M$ \\
\midrule
Qwen3-8B-Base & 0.85 & 0.92 & 0.92 & 0.75 \\
Llama-3.1-8B  & 0.75 & 0.92 & 0.92 & 0.84 \\
\bottomrule
\end{tabular}
\end{table}
\else
\begin{wraptable}[8]{r}{0.48\textwidth}
\vspace{-0.2\baselineskip}
\centering
\normalsize
\setlength{\tabcolsep}{2pt}
\renewcommand{\arraystretch}{1.15}
\caption{Head-set stability across disjoint splits.}
\vspace{2mm}
\label{tab:stability}
\begin{tabular*}{\linewidth}{@{\extracolsep{\fill}}lcccc@{}}
\toprule
Scorer & $32$K & $64$K & $128$K & $\mathcal{H}_M$ \\
\midrule
Qwen3-8B-Base & 0.85 & 0.92 & 0.92 & 0.75 \\
Llama-3.1-8B  & 0.75 & 0.92 & 0.92 & 0.84 \\
\bottomrule
\end{tabular*}
\end{wraptable}
\fi

\noindent
\textbf{Stability.} To test whether calibration depends on the specific documents, we recompute the per-tier top-$50$ heads using a disjoint calibration split of the same size (${\sim}400/400/200$ documents at $32$K/$64$K/$128$K). The resulting head sets are stable: per-tier Jaccard overlap ranges from $0.75$ to $0.92$, and the final three-tier intersection $\mathcal{H}_M$ reaches $0.84$ for Llama-3.1-8B and $0.75$ for Qwen3-8B-Base %
(Table~\ref{tab:stability}). Even the lowest value ($0.75$) corresponds to about $86\%$ of heads shared between disjoint splits, far above the near-zero overlap expected by chance. This indicates that the calibrated heads are largely insensitive to the particular calibration sample.

\par\vspace{2mm}

\textbf{Cross-model generality.}
Beyond the two main scoring models, we repeat calibration on two auxiliary
architectures, Mistral-Nemo-12B and Qwen3.5-9B-Base, for testing the generalization of SNAS.
Qwen3.5-9B-Base uses hybrid attention, so we calibrate only its eight
full-attention layers.
Table~\ref{tab:generality} shows that SNAS remains close to the strongest
baseline across scoring models of different sizes and architectures: it
slightly exceeds LongFilter with Mistral-Nemo-12B ($46.18$ vs.\ $45.96$
Ovr.) and trails it slightly with Qwen3.5-9B-Base ($46.33$ vs.\ $46.54$).
This suggests that the calibration-and-selection procedure extends beyond
the two main scoring models when recalibrated for each model.

\begin{table}[!htbp]
\centering\small
\caption{Cross-model generality on Common Crawl with auxiliary scoring models;
the downstream model is a fixed Llama-3-8B-Base. Best score per column within
each scorer in \textbf{bold}.}
\vspace{2mm}
\begin{tabular}{llccccc}
\toprule
Scorer & Method & HELMET$^{*}$ & LB\,v2 & RULER & MRCR-v2 & Ovr. \\
\midrule
\multirow{2}{*}{Mistral-Nemo-12B} & LongFilter & \textbf{64.73} & \textbf{27.30} & 75.31 & 16.50 & 45.96 \\
 & \textbf{SNAS} & 64.60 & 25.70 & \textbf{75.67} & \textbf{18.76} & \textbf{46.18} \\
\addlinespace
\multirow{2}{*}{Qwen3.5-9B-Base} & LongFilter & \textbf{65.02} & \textbf{26.50} & 73.26 & \textbf{21.40} & \textbf{46.54} \\
 & \textbf{SNAS} & 64.49 & 26.40 & \textbf{75.59} & 18.83 & 46.33 \\
\bottomrule
\end{tabular}
\label{tab:generality}
\end{table}

\section{CONCLUSION}
We presented SNAS, which applies prediction-level contrast only on a small calibration corpus to mine natural semantic needles and calibrate model-specific semantic long-range dependency heads, and then scores the full corpus with a single traversal per document using both distant-attention allocation and retrieved content. Under an identical continual-pretraining protocol, SNAS matches the strongest prior selector's average quality across Common Crawl, arXiv, and Books at substantially lower scoring cost, and holds up on a fixed-length pool, with ablations validating its main components.

\mpt{\textbf{Limitations.} For efficiency, SNAS scores only the first $64$K tokens of each document as an approximation of the full document. To study the effect of the scoring window, we rescore Books with the first $128$K tokens, since every Books document exceeds $64$K tokens. Downstream results are comparable, but scoring takes $2.6$--$2.9\times$ as long (Appendix~\ref{app:window}), so a longer prefix is not a cost-effective way to cover more of the document. Windows beyond $128$K remain untested. Low-cost scoring that covers the full document, for example by sampling segments across it, is left to future work.}

\subsection*{AI use statement}
Generative AI tools were used to assist with writing and implementation. They were used to improve the clarity and readability of author-written text and to accelerate routine programming tasks such as code completion, debugging, and refactoring. The research ideas, methodological design, experimental protocol, and interpretation of results were developed by the authors. All AI-assisted text and code were reviewed and verified by the authors.

\subsection*{Reproducibility statement}
We provide detailed descriptions of the calibration, data-selection, training, and evaluation procedures in the main text and appendices, including the relevant hyper-parameters, data construction, sequence packing, and evaluation protocols. All main results use matched candidate pools, budgets, and training configurations and are averaged over three random seeds. The \cro{supplementary material contains the core code for semantic-needle mining, head calibration, document scoring, and data selection. See the project page: \snasurl.}

\bibliography{iclr2027_conference}
\bibliographystyle{iclr2027_conference}

\clearpage
\appendix

\section{Training Setup and Design-Choice Ablations}
\label{app:training-full}

This appendix describes the composite scores (Appendix~\ref{app:protocol}), the
construction and packing of the training corpus (Appendix~\ref{app:corpus}), the
choice of the token budget (Appendix~\ref{app:budget}), \cro{the hyper-parameters
(Appendix~\ref{app:train-config}), and results with a larger trained model
(Appendix~\ref{app:larger-model}).}

\subsection{Composite Scores}
\label{app:protocol}

As in the main paper, every result in this appendix reports the four
long-context suites (HELMET$^{*}$, LongBench~v2, RULER and MRCR-v2) together with
their unweighted mean \emph{Ovr.}

\subsection{Corpus Construction and Sequence Packing}
\label{app:corpus}

\textbf{Mixture.} The continued-pretraining corpus is drawn from three
SlimPajama domains (\mpt{arXiv, Books, and Common Crawl}), and each domain is treated as
an independent training set. The long side reuses the LongFilter candidate
pools, \mpt{with ${\sim}10$B tokens of long documents per domain and ${\sim}30$B
in total (Table~\ref{tab:pool-stats})}. The short side is one fixed set of same-domain documents
under $32$K tokens per domain.

\begin{table}[h]
\caption{\mpt{Candidate pools. Token counts use the Llama-3.1 tokenizer. The ``${>}64$K'' column gives the share of documents longer than the $64$K scoring window.}}
\vspace{2mm}
\label{tab:pool-stats}
\centering\small
\setlength{\tabcolsep}{6pt}
\begin{tabular}{lccc}
\toprule
\mpt{Domain} & \mpt{Documents} & \mpt{Tokens} & \mpt{${>}64$K} \\
\midrule
\mpt{Common Crawl} & \mpt{156{,}938} & \mpt{10.0B} & \mpt{30.1\%} \\
\mpt{arXiv} & \mpt{290{,}297} & \mpt{10.0B} & \mpt{7.1\%} \\
\mpt{Books} & \mpt{65{,}223} & \mpt{10.0B} & \mpt{100\%} \\
\bottomrule
\end{tabular}
\end{table}

\textbf{Controlled variables.} Selection acts only on the long pool. A method
ranks the long candidate pool of a domain and keeps the top $1.6$B tokens. The
short side is shared by every method and fixed at $0.4$B tokens per domain. Long
and short are then combined at $8{:}2$ into a $2$B-token per-domain training set,
mixed and packed once, and consumed in the same order by every run. Runs
therefore differ only in which long documents enter training, so differences in
the main results can be attributed to the selection method.

\textbf{Routing by length.} Every document is tokenized and wrapped with the
model's BOS/EOS tokens, then routed by length. Documents longer than the $128$K
window are cut into consecutive full-window blocks, and each block becomes one
training sequence. The remainder returns to the packing pool if it has at least
$10{,}240$ tokens and is dropped otherwise. The packing pool holds these
remainders and all documents that fit in the window.

\textbf{Packing.} The pool is packed into $131{,}072$-token
($128$K) sequences by Best-Fit-Decreasing (BFD) packing~\citep{bfd}: documents are
visited in decreasing length order and each is placed in the bin with the smallest
remaining capacity that can still hold it, a new bin being opened only when none
can. BFD never splits a document to fill a bin and still reaches a token fill
rate above $0.94$ in every domain.

\textbf{Independence inside a packed sequence.} Position IDs restart at zero for
every document, and a block-diagonal attention mask lets each token attend only
to earlier tokens of the same document. This is the document-masked packing of
ProLong~\citep{prolong_train}. It keeps positional and attention signals from
crossing document boundaries. For context parallelism each document is padded to a
multiple of $2\times\mathrm{CP}=8$ tokens with the end-of-sequence token. The loss
label of every padding position is set to $-100$, as is the label of the first
token of each document, which removes the boundary loss induced by the standard
causal label shift.

\subsection{Token Budget}
\label{app:budget}

\textbf{Setup.} Every main-paper model is continued-pretrained on $2$B tokens
per domain. \mpt{We fix this budget with a pilot run before the main
experiments. The run trains Llama-3-8B-Base without any selector or scoring
model and sweeps the per-domain CPT budget from $1$B to $5$B. Everything else
matches the main experiments: the $8{:}2$ mixture, the $128$K CPT${+}$SFT
pipeline with identical instruction tuning, the benchmarks and the Ovr.\
aggregation (Table~\ref{tab:budget-ablation}). The run takes no part in the
method comparisons of Table~\ref{tab:main}.}

\textbf{Results.} The $1\!\to\!2$B step gives the largest gain in the sweep
($+1.87$ Ovr.), and MRCR-v2 rises from $20.70$ to $26.09$. Beyond $2$B the
steps are $-0.94$, $+0.86$ and $+0.43$ Ovr., so the whole $2$B$\to$$5$B range
adds only $+0.35$ Ovr.\ for $2.5\times$ the compute. A $2$B budget therefore
captures most of the gain and avoids over-training on a fixed long-document
pool, which could narrow the differences between selection methods.

\textbf{Per-suite trends.} HELMET$^{*}$ and RULER keep improving slowly with
budget ($61.39\!\to\!63.38$ and $76.20\!\to\!78.58$), while LongBench~v2 and
MRCR-v2 peak at $2$B and then drop by $1.10$ and $1.88$ points. The two trends
largely cancel in Ovr.

\begin{table}[t]
\centering
\small
\setlength{\tabcolsep}{6pt}
\renewcommand{\arraystretch}{1.15}
\caption{Continued-pretraining token budget (Llama-3-8B-Base, $128$K
CPT${+}$SFT). Arrows give the change in Ovr.\ from the previous budget. Best per
column in \textbf{bold}.}
\vspace{2mm}
\label{tab:budget-ablation}
\begin{tabular}{@{}lccccl@{}}
\toprule
\textbf{CPT budget} & \textbf{HELMET$^{*}$} & \textbf{LB~v2} & \textbf{RULER}
& \textbf{MRCR-v2} & \textbf{Ovr.} \\
\midrule
$1$B & $61.70$ & $25.10$ & $76.12$ & $20.70$ & $45.90$ \\
\textbf{$2$B (ours)} & $61.39$ & $\mathbf{27.40}$ & $76.20$ & $\mathbf{26.09}$ & $47.77$\,{\scriptsize\textcolor{upgreen}{$\uparrow$\,1.87}} \\
$3$B & $62.43$ & $25.20$ & $78.40$ & $21.30$ & $46.83$\,{\scriptsize\textcolor{downred}{$\downarrow$\,0.94}} \\
$4$B & $62.48$ & $26.00$ & $\mathbf{78.68}$ & $23.61$ & $47.69$\,{\scriptsize\textcolor{upgreen}{$\uparrow$\,0.86}} \\
$5$B & $\mathbf{63.38}$ & $26.30$ & $78.58$ & $24.21$ & $\mathbf{48.12}$\,{\scriptsize\textcolor{upgreen}{$\uparrow$\,0.43}} \\
\bottomrule
\end{tabular}
\end{table}

\subsection{Hyper-parameters}
\label{app:train-config}

Our base models are continually pretrained from their native context length to
$128$K and then instruction-tuned on UltraChat-200K with prompt-token masking (loss
on responses only). Both stages run in MS-Swift with a Megatron backend and share
the optimizer, schedule and parallel layout. Table~\ref{tab:hparams} lists them
side by side and marks entries that do not apply to a stage with ``---''. All
results in the paper use this configuration, except for the variable being
ablated. Throughput and wall-clock time are measured on one Common Crawl run and
count all packed sequence slots, including padding.

\begin{table}[t]
\centering
\small
\setlength{\tabcolsep}{10pt}
\renewcommand{\arraystretch}{1.18}
\caption{Training hyper-parameters for both stages, shared by all base models.}

\label{tab:hparams}
\begin{tabular}{@{}lcc@{}}
\toprule
\textbf{Hyper-parameter} & \textbf{Continued pretraining} & \textbf{Instruction tuning} \\
\midrule
Training data             & SlimPajama (3 domains)   & UltraChat-200K \\
Context length (train)    & $128$K                   & $128$K \\
RoPE base $\theta$        & $2\times10^{8}$ (ABF)    & inherited \\
Budget                    & $2$B tokens / domain     & $1$ epoch \\
Global batch size         & $8$ seq ($\approx1$M tok) & $8$ seq \\
Micro batch size          & $1$                      & $1$ \\
Peak learning rate        & $8\times10^{-6}$         & $8\times10^{-6}$ \\
Min learning rate         & $8\times10^{-7}$         & $8\times10^{-7}$ \\
LR schedule / warmup      & cosine / $10\%$          & cosine / $10\%$ \\
Optimizer                 & AdamW ($0.9$, $0.95$)    & AdamW \\
Weight decay              & $0.1$                    & --- \\
Gradient clipping         & $1.0$                    & --- \\
Loss masking              & padding + doc.\ BOS      & prompt tokens \\
Precision                 & bfloat16                 & bfloat16 \\
Attention backend         & FlashAttention-3         & FlashAttention-3 \\
Activation recomputation  & full                     & full \\
Parallelism (TP/CP/PP/DP) & $2/4/1/4$                & $2/4/1/4$ \\
Hardware                  & \mpt{$4$ nodes $\times$ $8$ H800} & \mpt{$4$ nodes $\times$ $8$ H800} \\
Throughput (tokens/s/GPU) & ${\approx}3.3$K & ${\approx}7.1$K \\
Wall-clock time / run  & $5.5$\,h        & $0.3$\,h \\
GPU-hours / run        & ${\approx}175$  & ${\approx}10$ \\
\bottomrule
\end{tabular}
\end{table}

\begin{mptchanges}

\subsection{A Larger Trained Model}
\label{app:larger-model}
The trained model in Table~\ref{tab:main} is Llama-3-8B-Base. Here we keep the
Llama-3.1-8B scorer and the Common Crawl pool and train Qwen3-14B-Base instead.
The rest of the pipeline follows Table~\ref{tab:main}. SNAS exceeds LongFilter
by $0.59$ Ovr.\ (Table~\ref{tab:larger-model}), compared with $0.28$ for the 8B
trained model in the same setting. The two are close on RULER, and SNAS is
higher on the other three suites. One possible reason is that a larger model
better uses the long-range dependencies in the selected data. Selection
cost depends only on the scoring model, so Table~\ref{tab:efficiency}'s cost
advantage is unchanged.

\begin{table}[t]
\caption{Training Qwen3-14B-Base (Llama-3.1-8B scorer, Common Crawl, rest as in Table~\ref{tab:main}).}
\vspace{2mm}
\label{tab:larger-model}
\centering\small
\begin{tabular}{lccccc}
\toprule
Method & HELMET$^{*}$ & LB\,v2 & RULER & MRCR-v2 & Ovr. \\
\midrule
LongFilter & 66.47 & 33.30 & \textbf{85.76} & 16.15 & 50.42 \\
\rowcolor{gray!10}\textbf{SNAS (ours)} & \textbf{67.03} & \textbf{34.40} & 85.56 & \textbf{17.05} & \textbf{51.01} \\
\bottomrule
\end{tabular}
\end{table}

\end{mptchanges}

\begin{mptchanges}
\section{Scoring Cost, Normalization, and Signal Analyses}
\label{app:extra-analyses}

\subsection{Calibration Cost and Break-even Scale}
\label{app:calib-cost}
We rerun and time one full head calibration for Llama-3.1-8B under the timing
setup of Table~\ref{tab:efficiency}: H800 GPUs, bf16, one process per GPU, batch
size $1$, excluding model loading and the first warm-up document.
Table~\ref{tab:calib-cost} gives the cost per length tier. Calibration uses
about $1{,}000$ documents (${\sim}65$M tokens), less than $0.3\%$ of our
$30$B-token candidate pools. The repeated short/long predictions run only on
these documents and do not grow with the candidate pool. The calibration set
mixes the three domains, and one head set $\mathcal{H}_M$ serves all of them, so
our three pools pay this cost once. Calibrating on a quarter of the documents
(${\sim}12$ GPU-hours) gives a head set with Jaccard $0.87\pm0.06$ to the full one.

\begin{table}[t]
\caption{Calibration cost per length tier (Llama-3.1-8B).}
\vspace{2mm}
\label{tab:calib-cost}
\centering\small
\setlength{\tabcolsep}{6pt}
\begin{tabular}{lccc}
\toprule
Tier & Scanned docs & Retained docs & GPU-h \\
\midrule
32K & 402 & 393 & 7.4 \\
64K & 402 & 398 & 17.4 \\
128K & 198 & 196 & 24.2 \\
\midrule
\textbf{Total} & \textbf{1{,}002} & \textbf{987} & \textbf{49.0} \\
\bottomrule
\end{tabular}
\end{table}

Calibration is paid once per scoring model, whereas scoring is paid for every
document. At the throughputs of Table~\ref{tab:efficiency} ($0.225$ doc/s for
SNAS, $0.125$ for LongFilter), SNAS saves $3.56$ GPU-seconds per document, so the
calibration cost is recovered after about $50$K documents (${\sim}3.2$B tokens at
the mean Common Crawl length). Beyond that point SNAS saves about $15$ GPU-hours
per $1$B tokens (Table~\ref{tab:breakeven}).

\begin{table}[t]
\caption{Total selection cost with calibration included, as a function of the candidate-corpus size.}
\vspace{2mm}
\label{tab:breakeven}
\centering\small
\setlength{\tabcolsep}{5pt}
\begin{tabular}{lcccc}
\toprule
Corpus & SNAS scoring $+$ calib.\ (GPU-h) & Calib.\ share & LongFilter (GPU-h) & SNAS saving \\
\midrule
10B & $194.2+49.0=243.2$ & 20.1\% & 348.1 & 30\% \\
\textbf{30B} & $\mathbf{582.6+49.0=631.6}$ & \textbf{7.8\%} & \textbf{1{,}044.3} & \textbf{40\%} \\
100B & $1{,}942+49.0=1{,}991$ & 2.5\% & 3{,}481 & 43\% \\
1T & $19{,}420+49.0=19{,}469$ & 0.25\% & 34{,}810 & 44\% \\
\bottomrule
\end{tabular}
\end{table}

\subsection{Normalization of the Attention Statistic}
\label{app:zscore}
The LongAttn baseline and the SNAS signal $a(d)$ both follow the definition of
LongAttn~\citep{longattn}, with the same proportion and variance terms and the
same aggregation order. They differ from it only in normalization over the
candidate pool. LongAttn uses Z-score (its Eq.~8), and we use min-max for both.
The baseline and $a(d)$ then differ only in their heads (layer~$0$, $32$ heads
vs.\ $\mathcal{H}_M$) and query positions (all vs.\ $2{,}048$ equally spaced
positions).

Table~\ref{tab:zscore-overlap} compares the two normalizations on the full pools
with the Llama scorer at a $16\%$ token budget. SNAS's $a(d)$ changes little in
all three domains. Since $a(d)$ is one term of the rank fusion, the final SNAS
selection changes even less, with $97.2\%$, $99.8\%$, and $99.0\%$ token overlap
on the equally spaced subsamples of Common Crawl, arXiv, and Books. The LongAttn
baseline also changes little on Common Crawl and Books, but changes substantially
on arXiv.

\begin{table}[t]
\caption{Min-max vs.\ Z-score normalization of the attention statistic (Llama scorer, full pools, $16\%$ token budget). $\rho$: Spearman correlation of the scores. Overlap: token overlap of the selections.}
\vspace{2mm}
\label{tab:zscore-overlap}
\centering\small
\setlength{\tabcolsep}{5pt}
\begin{tabular}{llccc}
\toprule
Signal & Metric & Common Crawl & arXiv & Books \\
\midrule
\multirow{2}{*}{SNAS $a(d)$ ($\mathcal{H}_M$)} & $\rho$ & 0.994 & 0.988 & 0.995 \\
 & Overlap & 95.8\% & 94.0\% & 95.4\% \\
\midrule
\multirow{2}{*}{LongAttn (layer 0, 32 heads)} & $\rho$ & 0.991 & 0.732 & 0.986 \\
 & Overlap & 91.2\% & \textbf{55.5\%} & 92.7\% \\
\bottomrule
\end{tabular}
\end{table}

We therefore reselect arXiv with the original Z-score definition and retrain the
LongAttn baseline, keeping all other settings (Table~\ref{tab:zscore-arxiv}).
The Z-score version reaches $40.06$ Ovr., $0.56$ above the min-max version and
$3.71$ below SNAS. The comparison with SNAS does not depend on how the baseline
is normalized.

\begin{table}[t]
\caption{LongAttn on arXiv (Llama scorer) under the two normalizations.}
\vspace{2mm}
\label{tab:zscore-arxiv}
\centering\small
\setlength{\tabcolsep}{4pt}
\begin{tabular}{lccccc}
\toprule
Method & HELMET$^{*}$ & LB\,v2 & RULER & MRCR-v2 & Ovr. \\
\midrule
LongAttn, min-max (Table~\ref{tab:main}) & 54.17 & 24.40 & 71.97 & 7.45 & 39.50 \\
LongAttn, Z-score & 56.46 & 23.40 & 72.31 & 8.05 & 40.06 \\
\rowcolor{gray!10}\textbf{SNAS (ours)} & \textbf{64.47} & \textbf{27.60} & \textbf{73.60} & \textbf{9.43} & \textbf{43.77} \\
\bottomrule
\end{tabular}
\end{table}

\subsection{Components of the Retrieved-Content Signal}
\label{app:v-components}
The signal $v$ (Section~\ref{sec:scoring}) is built in four steps: distance
bands over the attention-weighted value norm of the distant keys, the
$(1-\mathrm{sink})$ discount, the mean over each head's top $1\%$ of queries, and
the mean over $\mathcal{H}_M$. Each variant in Table~\ref{tab:v-components}
starts from the full $v$ and removes or replaces one or more of these steps,
keeping $a$, $\mathcal{H}_M$, and the fusion $S=\mathrm{rank}(a)+\mathrm{rank}(v)$
fixed. We rescore without retraining on equally spaced subsamples of the three
pools ($19{,}620$, $1{,}528$, and $1{,}557$ documents for Common Crawl, arXiv,
and Books) and report the token overlap of the resulting selection with full
SNAS at a $16\%$ budget.

\begin{table}[t]
\caption{Selection overlap with full SNAS when $v$ is modified ($16\%$ token budget). $\rho$: Spearman correlation with the full $v$ on Common Crawl. The last row (no $v$) is a signal-level control.}
\vspace{2mm}
\label{tab:v-components}
\centering\small
\setlength{\tabcolsep}{3pt}
\begin{tabular}{p{3.6cm}p{4.4cm}cccc}
\toprule
Variant & Change relative to the full $v$ & $\rho$ (CC) & CC & arXiv & Books \\
\midrule
No distance bands & Sum all distant keys into one vector & 1.000 & 98.8\% & 98.2\% & 98.7\% \\
No sink discount & Drop $(1-\mathrm{sink})$ & 0.996 & 97.6\% & 95.8\% & 95.9\% \\
Mean over all queries & Replace the top-$1\%$ mean & 0.874 & 79.0\% & 88.1\% & 76.8\% \\
Attention-weighted value norm only & Drop all three steps above & 0.756 & 66.3\% & 88.3\% & 78.8\% \\
No cancellation between vectors & As above, but take norms before the attention-weighted sum & 0.786 & 74.1\% & 84.6\% & 70.6\% \\
Value size only & As above, without attention: mean value norm of distant keys & 0.601 & 57.3\% & 49.3\% & 62.8\% \\
\midrule
$a$ only & Remove $v$ & -- & \textbf{39.2\%} & \textbf{74.3\%} & \textbf{51.7\%} \\
\bottomrule
\end{tabular}
\end{table}

Distance bands and the sink discount change the selection by at most $4.2\%$.
The top-$1\%$ query aggregation matters most. Averaging over all queries changes
$12$--$23\%$ of the selection. The signal is also not a plain value magnitude.
The attention-weighted value norm alone changes $12$--$34\%$, and dropping
attention as well changes $37$--$51\%$. Removing $v$ leaves only $39.2\%$,
$74.3\%$, and $51.7\%$ overlap, so $v$ adds information beyond $a$. In training
(Table~\ref{tab:abl-score}), the attention-weighted value norm improves on $a$
only by $0.15$ Ovr.\ and the full $v$ by $0.58$. This suggests that the other
steps, mainly the top-$1\%$ aggregation, provide most of the gain.

\subsection{Scoring Window}
\label{app:window}
All selectors score the first $64$K tokens of each document, the window of the
official LongFilter implementation~\citep{longfilter}, so the comparison does
not favor SNAS. Scores only decide which documents are selected, and selected
documents enter training in full. FineWeb-Edu~\citep{fineweb} and the method
of \citet{messmer2025} also score document prefixes.

We test the window on Books, where it matters most. Every Books document exceeds
$64$K, and $57.3\%$ of Books tokens lie beyond the first $64$K, compared with
$20.6\%$ for Common Crawl and $8.1\%$ for arXiv. On Books, scores from the first
$64$K and the first $128$K tokens have Spearman $\rho=0.773$. On Books documents of at least $128$K
tokens, the longer window raises the per-document scoring time by $2.90\times$
for SNAS and $2.63\times$ for LongFilter (Table~\ref{tab:window-cost}).

\begin{table}[t]
\caption{Single-GPU scoring time per Books document of ${\geq}128$K tokens (setup as in Table~\ref{tab:efficiency}).}
\vspace{2mm}
\label{tab:window-cost}
\centering\small
\setlength{\tabcolsep}{6pt}
\begin{tabular}{lccc}
\toprule
Method & First 64K (s) & First 128K (s) & Ratio \\
\midrule
LongFilter & 10.05 & 26.39 & 2.63$\times$ \\
\rowcolor{gray!10}\textbf{SNAS (ours)} & 6.03 & 17.46 & 2.90$\times$ \\
\bottomrule
\end{tabular}
\end{table}

We then rescore Books with the first $128$K tokens for both methods and retrain
with all other settings as in Table~\ref{tab:main}
(Table~\ref{tab:window-downstream}). The longer window does not help either
method. Ovr.\ changes by $-0.11$ for SNAS and $-0.16$ for LongFilter, and no
suite moves by more than one point. SNAS still leads LongFilter by $0.73$ Ovr.\
($0.68$ at $64$K). Since the $128$K window costs $2.6$--$2.9\times$ more without
a downstream gain, we keep the first $64$K tokens.

\begin{table}[t]
\caption{Books (Llama-3.1-8B scorer) with the first $64$K or the first $128$K tokens scored. Means over three seeds.}
\vspace{2mm}
\label{tab:window-downstream}
\centering\small
\setlength{\tabcolsep}{4pt}
\begin{tabular}{lccccc}
\toprule
Method & HELMET$^{*}$ & LB\,v2 & RULER & MRCR-v2 & Ovr. \\
\midrule
LongFilter, first 64K (Table~\ref{tab:main}) & 64.92 & 27.15 & 76.09 & 17.45 & 46.40 \\
LongFilter, first 128K & 65.83 & 27.23 & 75.19 & 16.69 & 46.24 \\
\rowcolor{gray!10}\textbf{SNAS}, first 64K (Table~\ref{tab:main}) & 65.55 & 27.70 & 76.05 & 19.03 & \textbf{47.08} \\
\rowcolor{gray!10}\textbf{SNAS}, first 128K & 65.39 & 27.37 & 75.45 & 19.65 & 46.97 \\
\bottomrule
\end{tabular}
\end{table}
\end{mptchanges}

\section{Evaluation Suite Details}
\label{app:eval-suites}

This section describes the four long-context suites used in
Section~\ref{sec:main-results}. Every number comes from a deterministic,
rule-based metric on a $0$--$100$ scale. A suite score is the equally weighted
mean over its tasks, and \emph{Ovr.}\ averages the four suite scores
(Table~\ref{tab:eval-suites}).

\begin{table}[t]
\centering
\small
\setlength{\tabcolsep}{4pt}
\renewcommand{\arraystretch}{1.15}
\caption{The four evaluation suites used in this work. Each suite contributes a
single aggregate score on a $0$--$100$ scale, and \emph{Ovr.}\ is their unweighted
mean.}
\vspace{2mm}
\label{tab:eval-suites}
\begin{tabular}{@{}llp{2.9cm}p{3.1cm}@{}}
\toprule
\textbf{Suite} & \textbf{Context} & \textbf{Scoring} & \textbf{Capability probed} \\
\midrule
HELMET$^{*}$       & $32$/$64$/$128$K & SubEM, NDCG@10, recall, accuracy & Retrieval, re-ranking, citation, ICL \\
RULER               & $4$K--$128$K     & String-match accuracy            & Variable tracking, word aggregation \\
LongBench\,v2 & $8$K--$2$M words & Six-domain macro-accuracy       & Realistic understanding \& reasoning \\
MRCR-v2             & $16$K--$128$K    & String-similarity ratio          & Multi-round needle disambiguation \\
\bottomrule
\end{tabular}
\end{table}

\paragraph{HELMET$^{*}$.}
HELMET$^{*}$~\citep{helmet} denotes the nine HELMET tasks we run at
$32$K/$64$K/$128$K (Table~\ref{tab:helmet-junhao}). They cover five capability
groups (retrieval-augmented QA, passage re-ranking, citation-grounded answering,
synthetic recall, and many-shot in-context learning), each scored by a
deterministic metric without an LLM judge (SubEM, NDCG@10, STR-EM/Rec@5, recall,
or accuracy). We skip
HELMET's long-document QA and summarization tasks, whose official protocols grade
free-form text with a model judge. The suite score is the mean over these nine tasks.

\begin{table}[t]
\centering
\small
\setlength{\tabcolsep}{5pt}
\renewcommand{\arraystretch}{1.15}
\caption{The nine retained HELMET$^{*}$ tasks, grouped by capability and reported at $32$K/$64$K/$128$K.}
\vspace{2mm}
\label{tab:helmet-junhao}
\begin{tabular}{@{}lllp{4.0cm}@{}}
\toprule
\textbf{Capability} & \textbf{Task} & \textbf{Metric} & \textbf{Probe} \\
\midrule
Retrieval-augmented QA                  & PopQA           & SubEM    & Entity-centric open-domain lookup \\
                                        & JSON KV         & SubEM    & Value retrieval from a large JSON map \\
\midrule
Passage re-ranking                      & MS MARCO        & NDCG@10  & Relevance ordering of retrieved passages \\
\midrule
Citation                                & ALCE ASQA       & STR-EM   & Attributed answers to ambiguous questions \\
                                        & ALCE QAMPARI    & Rec@5    & List answers with supporting citations \\
\midrule
Synthetic recall                        & RULER NIAH MK-2 & Recall   & Numeric needle amid distractor keys \\
                                        & RULER NIAH MK-3 & Recall   & UUID-valued needle amid distractor keys \\
                                        & RULER NIAH MV   & Recall   & Several values tied to one key \\
\midrule
Many-shot ICL                           & CLINC150        & Accuracy & Intent labelling under many demos \\
\bottomrule
\end{tabular}
\end{table}

\paragraph{RULER.}
RULER~\citep{ruler} is a synthetic probe with fully controllable sequence length. We
evaluate it from $4$K to $128$K on variable tracking and common/frequent-word
extraction. We exclude its needle-in-a-haystack and QA families because
HELMET$^{*}$ already covers closely related retrieval skills. Scores use RULER's
string-match accuracy.

\paragraph{LongBench\,v2.}
LongBench\,v2~\citep{longbenchv2} contributes realistic, human-curated
multiple-choice questions over inputs ranging up to millions of words. It spans
single- and multi-document QA, long in-context learning, long-dialogue and
code-repository understanding, and structured-data reasoning. Its score is the
unweighted mean of multiple-choice accuracy across the six domains.

\paragraph{MRCR-v2.}
MRCR-v2~\citep{mrcr} casts multi-round co-reference resolution as a long multi-turn
dialogue in which the model must locate and reproduce the correct one among several
near-identical needles. We use its $16$K--$128$K split and measure the
string-similarity ratio between the prediction and the reference.

\section{\texorpdfstring{\cro{Examples of Semantic Needles}}{Examples of Semantic Needles}}
\label{app:needle-examples}

\begin{figure}[t]
\centering
\includegraphics[width=\linewidth]{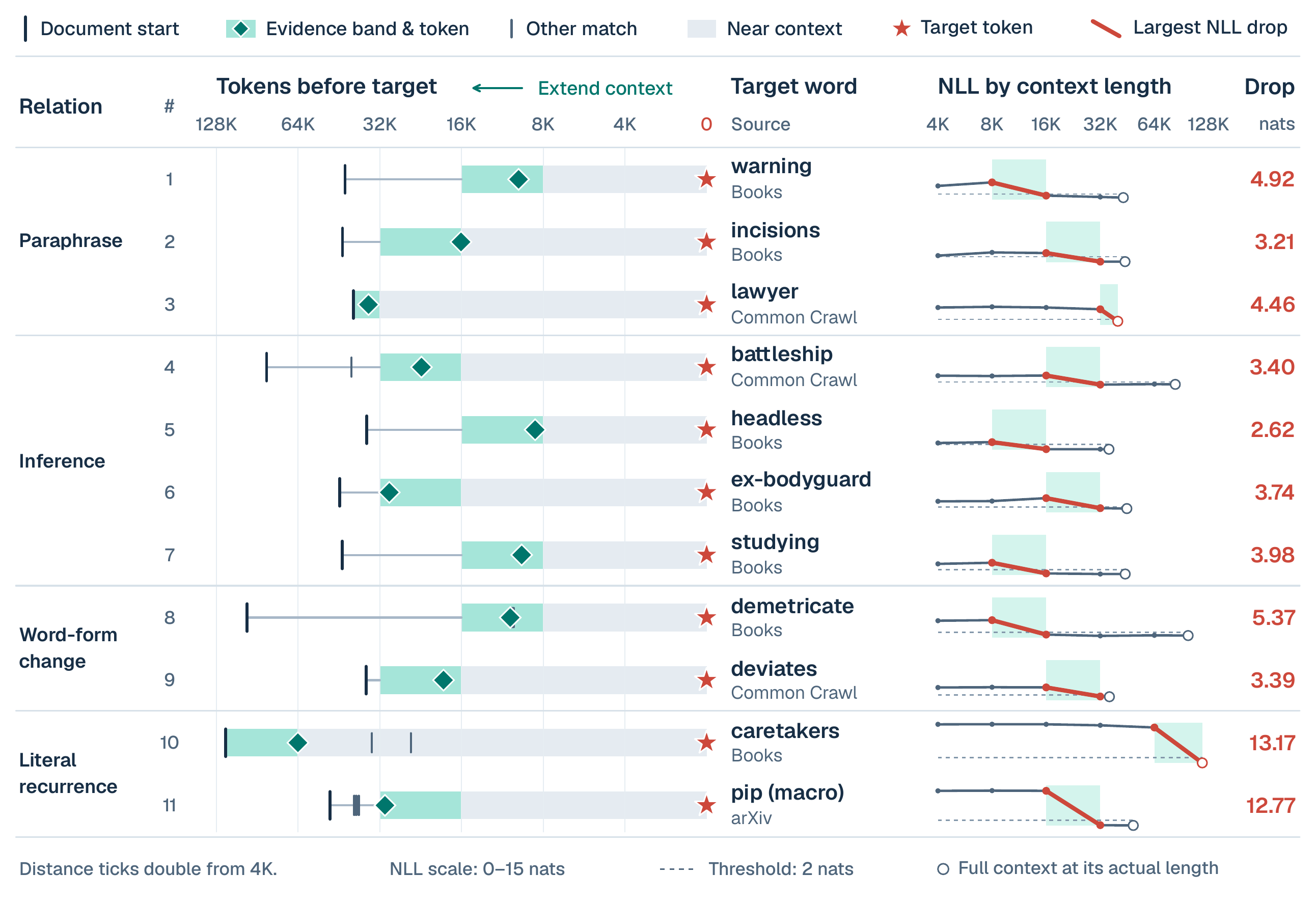}
\caption{The eleven semantic needles in Table~\ref{tab:needle-examples}. Left: context extends leftward from
the target (red star) toward the document start (vertical bar). The teal band marks the context added at
the largest drop in target NLL (red segment on the right). Gray denotes nearer context. Diamonds mark the
evidence shown in the examples; short ticks mark other occurrences of the evidence cue (1--9) or target
word (10--11). Open circles show full prefixes at their actual lengths; dashed lines mark $\beta=2$ nats.}
\label{fig:needle-examples}
\end{figure}

\begin{table}[h]
\caption{The eleven semantic needles shown below (Llama-3.1-8B calibration, 64K and 128K tiers). In examples 1--9 the target word occurs neither in the band nor in the near region. In examples 10--11 it already occurs in the band. $d$: distance in tokens from the target to the displayed evidence token. NLL in nats at the shortest (4K) and the full context.}
\vspace{2mm}
\label{tab:needle-examples}
\centering\small
\setlength{\tabcolsep}{4pt}
\begin{tabular}{rlllcrcc}
\toprule
\# & Domain & Kind & Target word & Band & $d$ & NLL 4K & NLL full \\
\midrule
\multicolumn{8}{c}{\textit{Target word absent from the band and the near region}} \\
\midrule
1 & Books & Paraphrase & warning & [8K, 16K) & 10{,}099 & 5.04 & 0.70 \\
2 & Books & Paraphrase & incisions & [16K, 32K) & 16{,}458 & 2.40 & 0.17 \\
3 & Common Crawl & Paraphrase & lawyer & [32K, $\infty$) & 36{,}075 & 6.39 & 1.27 \\
4 & Common Crawl & Inference & battleship & [16K, 32K) & 23{,}020 & 4.31 & 1.09 \\
5 & Books & Inference & headless & [8K, 16K) & 8{,}776 & 2.56 & 0.24 \\
6 & Books & Inference & ex-bodyguard & [16K, 32K) & 30{,}236 & 4.16 & 1.46 \\
7 & Books & Inference & studying & [8K, 16K) & 9{,}838 & 4.17 & 0.40 \\
8 & Books & Word-form change & demetricate & [8K, 16K) & 10{,}837 & 6.32 & 0.80 \\
9 & Common Crawl & Word-form change & deviates & [16K, 32K) & 19{,}090 & 4.76 & 1.33 \\
\midrule
\multicolumn{8}{c}{\textit{Target word already in the band}} \\
\midrule
10 & Books & Literal recurrence & caretakers & [64K, $\infty$) & 65{,}668 & 14.35 & 0.01 \\
11 & arXiv & Literal recurrence & pip (macro) & [16K, 32K) & 31{,}373 & 12.90 & 0.03 \\
\bottomrule
\end{tabular}
\end{table}

\begin{table}[h]
\caption{Literal checks on the selected evidence band for all 64K/128K-tier targets. $k$: token length of the longest phrase ending at the target that also occurs in the band. Classes are disjoint.}
\vspace{2mm}
\label{tab:needle-literal}
\centering\small
\setlength{\tabcolsep}{4pt}
\begin{tabular}{p{5.6cm}cccc}
\toprule
Check & arXiv & Books & Common Crawl & All \\
\midrule
Phrase match ($k\ge 4$) in band, none in near region & 31.3\% & 14.3\% & 25.0\% & 23.5\% \\
Word in band, absent from near region & 9.6\% & 26.6\% & 17.8\% & 18.0\% \\
Word also in near region, or short match & 39.4\% & 41.5\% & 39.1\% & 40.0\% \\
No literal overlap in band or near region & 9.0\% & 16.9\% & 11.4\% & 12.4\% \\
Duplicated passage ($k\ge 40$) & 10.7\% & 0.7\% & 6.7\% & 6.0\% \\
\midrule
Targets & 8{,}099 & 8{,}048 & 7{,}687 & 23{,}834 \\
\bottomrule
\end{tabular}
\end{table}

\begin{mptchanges}
Table~\ref{tab:needle-examples} lists eleven semantic needles from the 64K and 128K calibration tiers of
Llama-3.1-8B, and Figure~\ref{fig:needle-examples} places each one on a distance axis next to its NLL ladder.
They cover the three domains and evidence distances from 9K to 66K tokens. In examples 1--9 the target word
occurs neither in the band nor in the near region, and the evidence is related to the target only through its
meaning: \textcolor{snpara}{\textbf{paraphrase}} (1--3: the same event, object, or person is described again
in other words), \textcolor{sninf}{\textbf{inference}} (4--7: the target follows from an earlier fact combined
with world knowledge or the story), and \textcolor{snform}{\textbf{word-form change}} (8--9: the same stem
returns in another part of speech). Examples 10--11 are \textcolor{snverb}{\textbf{literal recurrences}}, in
which the target word itself occurs in the band, and serve as a reference point. Most needles have literal
evidence (Table~\ref{tab:needle-literal}). Examples 1--9 come from the
12.4\% of targets with no literal overlap, ranked by NLL drop, final NLL, and band distance, and we checked each
one by reading the document.

\paragraph{Indexing.} As in Section~3, the analyzed sequence has no BOS token. Target $x_t$ is predicted by
logit row $t-1$, and its attention query row is $t$\cro{, with the score on key $t$ masked before the softmax}. A band $[L_k, L_{k+1})$ corresponds to keys
$j \in (t-L_{k+1},\, t-L_k]$ with the first 128 sink keys excluded, and the last band extends to the start of the
document. $d=t-j$ is the distance to the evidence token shown.

\paragraph{Reading the boxes.} In each box the \sntok{target token} is red and the \sntw{rest of the target
word} is red bold. The \snev{evidence span} is highlighted, and context shared by the target and the evidence
window is \snshared{teal}. ``Link'' states the relation between evidence and target in words. The NLL ladder
gives the target NLL at every context length, and the largest drop, in red, defines the selected band. ``Check''
reports where else the target word (or, for examples 1--9, the evidence cue) occurs before the target.

\paragraph{Checks on the evidence band.} By construction, the selected band is the step of the ladder with the
largest NLL drop. We check two things that the construction does not guarantee: (i) \mpt{whether} the evidence lies inside
that band, and (ii) whether the target word also occurs in the near region $(t-L_k,\, t)$. In example~10 it
does: the word is already visible twice, yet the NLL stays above 13 nats until the band holding the quoted
sentence enters the context. Table~\ref{tab:needle-literal} applies the same automatic checks to all targets of
the two tiers, and its five classes are mutually exclusive. 41.5\% of the targets (first two rows) have literal
evidence in the band and none in the near region, and 12.4\% have no literal overlap that we can check
automatically. As a control on the 64K tier, the 4-gram ending at the
target occurs inside the band for 35.4\% of 10{,}654 targets, against 9.5\% inside a random interval of the
same width beyond 4K that does not overlap the band.

\end{mptchanges}

\begin{needlebox}{1}{snpara}{Paraphrase}{Books (64K tier)}{$d=10{,}099$ \quad band $[8K, 16K)$}
\textsf{\textbf{Target}}\par{\color{sndark} \ldots{}problem that confronted me. I would somehow have to prove to Dad that my suspicions about my stepfamily were not products of an overactive imagination. Without that, I would never be able to get him to leave Shadow Grove, which was something I was convinced was an absolute necessity. My dream of \snshared{my mother's} \sntok{warning} had been prophetic. Every moment we stayed on the premises we were \snshared{in danger}.\,\,After the conversation that Dad}\par\smallskip
\textsf{\textbf{Distant evidence}}\par{\color{sndark}  is a danger... a stranger... a danger..."\_\,\,\_"... in danger."\_ Another voice rose, like an echo of Lisette's.\,\,\_"\snshared{You and your father are both in terrible danger!}"\_\,\,I thought, but couldn't be certain, that \snev{the voice was my mother's}.\,\,At some point during that long and restless night, my dreaming must have been shaped and structured by the sound of the door to Josie's room}\par\smallskip
\textsf{\textbf{Link}} {Earlier, the narrator dreams that a voice, which she thinks is her mother's, says ``You and your father are both in terrible danger!''. The target refers back to that dream as ``my mother's warning''.}\par
\textsf{\textbf{NLL ladder}} {4K:\,5.04 $\rightarrow$ 8K:\,6.36 $\rightarrow$ \textcolor{sntgt}{\textbf{16K:\,1.44}} $\rightarrow$ 32K:\,0.93 $\rightarrow$ 64K:\,0.70}\par
\textsf{\textbf{Check}} {The target word ``warning'' occurs neither in the band nor in the near region. Two earlier tellings of the dream lie outside the band (d=36,997 and d=36,677). The 8K$\rightarrow$16K step alone lowers the NLL from 6.36 to 1.44 nats.}
\end{needlebox}

\begin{needlebox}{2}{snpara}{Paraphrase}{Books (64K tier)}{$d=16{,}458$ \quad band $[16K, 32K)$}
\textsf{\textbf{Target}}\par{\color{sndark}  he said; "do not speak to them--only watch what\,\,they do; for you must see all, that you may be fully acquainted with\,\,your duties." I was silent. The corpse was dragged to the brink and\,\,thrown in, as also that of the servant who had been killed close to the\,\,Sahoukar; \sntw{inc}\sntok{isions} \snshared{were made in their abdomens}, and sharpened stakes\,\,driven through them.\,\,"Were it not for}\par\smallskip
\textsf{\textbf{Distant evidence}}\par{\color{sndark} ; and they were quickly deposited\,\,in their last resting-place, the head of one over the feet of another,\,\,so that they might lie close.\,\,"We had better open them," said the Lugha, "for the ground is loose and\,\,they will swell."\,\,So \snev{gashes} \snshared{were made in their abdomens}, and the earth quickly filled in\,\,on them; it was stamped down, the top smoothed, and in a few}\par\smallskip
\textsf{\textbf{Link}} {An earlier burial describes the same act: ``So gashes were made in their abdomens''. The target restates it with a synonym, ``incisions'' for ``gashes''.}\par
\textsf{\textbf{NLL ladder}} {4K:\,2.40 $\rightarrow$ 8K:\,3.59 $\rightarrow$ 16K:\,3.36 $\rightarrow$ \textcolor{sntgt}{\textbf{32K:\,0.15}} $\rightarrow$ 64K:\,0.17}\par
\textsf{\textbf{Check}} {The target word ``incisions'' occurs neither in the band nor in the near region. ``Incision'' occurs nowhere before the target. The shared clause ``were made in their abdomens'' follows the target token, so it cannot help predict it.}
\end{needlebox}

\begin{needlebox}{3}{snpara}{Paraphrase}{Common Crawl (64K tier)}{$d=36{,}075$ \quad band $[32K, \infty)$}
\textsf{\textbf{Target}}\par{\color{sndark} \ldots{}find that he had dragged home to his hidden lair - and the most desirable? He was not sure.\,\,How could he tell that she might not have friends at no great distance? Friends to whom she might wish to return tomorrow, and to whom she would betray his hiding-place? He was not a man of war, but a \sntok{lawyer}; and he knew that the reign of law was over. He must be prepared to conform his life to -\,\,}\par\smallskip
\textsf{\textbf{Distant evidence}}\par{\color{sndark}  were on the defensive, for the crime of having two children in the nursery; and Helen was always polite to a guest, and had special reasons of importance (as they appeared then) for conciliating Mrs. Templeton. As for \snshared{Martin}, \snev{several years of law court practice} had taught him to conceal opinions till they were needed, and he contented himself with eliciting casually that she was a seventh child, and agreeing that}\par\smallskip
\textsf{\textbf{Link}} {Early in the novel, Martin is introduced through his ``several years of law court practice''. Much later the narration says he ``was not a man of war, but a lawyer'': the profession is named for the first time.}\par
\textsf{\textbf{NLL ladder}} {4K:\,6.39 $\rightarrow$ 8K:\,6.65 $\rightarrow$ 16K:\,6.39 $\rightarrow$ 32K:\,5.74 $\rightarrow$ \textcolor{sntgt}{\textbf{64K:\,1.27}}}\par
\textsf{\textbf{Check}} {The target word ``lawyer'' occurs neither in the band nor in the near region. It does not occur farther back either. The NLL stays above 5.7 nats up to 32K and drops below 1.3 only at the last step, when the start of the document enters the context.}
\end{needlebox}

\begin{needlebox}{4}{sninf}{Inference}{Common Crawl (128K tier)}{$d=23{,}020$ \quad band $[16K, 32K)$}
\textsf{\textbf{Target}}\par{\color{sndark}  Larry shared with his sweethearts, and he was always able to make some foolish heart ache over it.\,\,As I drew near home that morning, I saw Mrs. Harling out in her yard, digging round her mountain ash tree. It was a dry summer, and she had now no boy to help her. \snshared{Charley} was off in his \sntok{battles}\sntw{hip}, cruising somewhere on the Caribbean sea. I turned in at the gate --- it was with a feeling of}\par\smallskip
\textsf{\textbf{Distant evidence}}\par{\color{sndark}  Club became the Owl Club, and gave dances in the Masonic Hall once a week. I was invited to join, but declined. I was moody and restless that winter, and tired of the people I saw every day. \snshared{Charley Harling} was already at \snev{Annapolis}, while I was still sitting in Black Hawk, answering to my name at roll-call every morning, rising from my desk at the sound of a bell}\par\smallskip
\textsf{\textbf{Link}} {The band says that Charley Harling ``was already at Annapolis'', the U.S. Naval Academy. Years later he is ``off in his battleship''. Linking the two requires knowing what Annapolis is.}\par
\textsf{\textbf{NLL ladder}} {4K:\,4.31 $\rightarrow$ 8K:\,4.20 $\rightarrow$ 16K:\,4.39 $\rightarrow$ \textcolor{sntgt}{\textbf{32K:\,0.98}} $\rightarrow$ 64K:\,1.18 $\rightarrow$ 128K:\,1.09}\par
\textsf{\textbf{Check}} {The target word ``battleship'' occurs neither in the band nor in the near region. ``Annapolis'' occurs once in the band and once farther back (d=41,645, ``preparing for Annapolis''), never in the near region. Neither ``navy'' nor ``naval'' occurs before the target.}
\end{needlebox}

\begin{needlebox}{5}{sninf}{Inference}{Books (64K tier)}{$d=8{,}776$ \quad band $[8K, 16K)$}
\textsf{\textbf{Target}}\par{\color{sndark}  keep what I'd won, and I'd kill anyone who came after me.\,\,I'd killed plenty of times, back in those days, but I'd never killed a man merely to send a message. Sometimes, though, I'd killed to keep myself from getting killed, \_and\_ to send a message.\,\,But nothing like what happened to \sntw{head}\sntok{less} \snshared{Wayne}, whose death, according to his \snshared{tall killer with the ponytail}, had made some nameless and unknown}\par\smallskip
\textsf{\textbf{Distant evidence}}\par{\color{sndark}  hustled to keep up.\,\,"Forty-seven miles outside of town," I informed him, "due northeast, a car is on fire, with \snshared{a murdered man named Wayne} inside. Lotta tattoos, relatively short of stature, and much shorter now with \snev{his head blown to hell}. \snshared{The killer is a tall man}, about six foot four, long brown hair in a ponytail, scar beneath his left eye. He was talking}\par\smallskip
\textsf{\textbf{Link}} {The band reports a murder: ``a murdered man named Wayne \ldots{} much shorter now with his head blown to hell'', killed by a tall man with a ponytail. The target refers to the victim as ``headless Wayne''.}\par
\textsf{\textbf{NLL ladder}} {4K:\,2.56 $\rightarrow$ 8K:\,2.89 $\rightarrow$ \textcolor{sntgt}{\textbf{16K:\,0.27}} $\rightarrow$ 32K:\,0.25 $\rightarrow$ 64K:\,0.24}\par
\textsf{\textbf{Check}} {The target word ``headless'' occurs neither in the band nor in the near region. It does not occur farther back either. The band also holds a phone call about the same body, ``his head evaporated'' (d=9,449).}
\end{needlebox}

\begin{needlebox}{6}{sninf}{Inference}{Books (64K tier)}{$d=30{,}236$ \quad band $[16K, 32K)$}
\textsf{\textbf{Target}}\par{\color{sndark}  to the man, that's all, and Timms feels the same way."\,\,I was relieved. At least the cops weren't going after old Blue with guns drawn. I'd no doubt it was some kind of crime to fake one's death, but that one, I suspected, would be hard to prove. I just hoped \snshared{Sonny's} \sntw{ex}\sntok{-body}\sntw{guard} was not the trigger-happy sort.\,\,"Anything new from the pathologist?"\,\,"Oh, I nearly forgot}\par\smallskip
\textsf{\textbf{Distant evidence}}\par{\color{sndark}  in the main guest room. We're settled into our room upstairs, and Kenneth is next to us."\,\,"Who is he, this pistol-packing Kenneth?"\,\,"You've got sharp eyes," Sonny muttered, his own eyes half-closed. "Ken \snev{used to be the head} of my state police detail---\snshared{the governor's bodyguard}. We got along pretty well, and \snshared{when I left the statehouse}, I offered him a job}\par\smallskip
\textsf{\textbf{Link}} {Sonny, who has since left the statehouse, says that Ken ``used to be the head of my state police detail---the governor's bodyguard''. The target calls Ken ``Sonny's ex-bodyguard''.}\par
\textsf{\textbf{NLL ladder}} {4K:\,4.16 $\rightarrow$ 8K:\,4.24 $\rightarrow$ 16K:\,5.35 $\rightarrow$ \textcolor{sntgt}{\textbf{32K:\,1.61}} $\rightarrow$ 64K:\,1.46}\par
\textsf{\textbf{Check}} {The target word ``ex-bodyguard'' occurs neither in the band nor in the near region. The target token is ``-body'' after ``Sonny's ex''. ``Bodyguard'' occurs only in the evidence sentence, so the stem is literal but the ``ex-'' relation is not.}
\end{needlebox}

\begin{needlebox}{7}{sninf}{Inference}{Books (64K tier)}{$d=9{,}838$ \quad band $[8K, 16K)$}
\textsf{\textbf{Target}}\par{\color{sndark} \ldots{}night and mostly succeeded, but I knew the image would remain somewhere in me until my last day.\,\,Near the base of the falls, on farmer Burch's land, things had emerged from the earth. First the skeletons of two young men who had apparently died during the war that defined this country, the war \snshared{my father} had spent his life \sntok{studying}. Next, more bones, fragments of a skeleton barely two decades old. Another violent death, or just a}\par\smallskip
\textsf{\textbf{Distant evidence}}\par{\color{sndark}  the rest of the Confederacy.\,\,I was excited by all these discoveries and couldn't wait to share them with my parents. \snshared{My father} looked up from his newspaper and explained patiently that there was more to our history than what the teachers told, that it was \snev{the job of the historian} to uncover all of it.\,\,What's the rest of the story? I asked.\,\,He told me how the devout churchgoers who founded Pilgrim}\par\smallskip
\textsf{\textbf{Link}} {In a childhood memory, the narrator's father explains ``that it was the job of the historian to uncover all of it''. The target says the war is the one ``my father had spent his life studying'': the father is a historian, which the band implies but never states.}\par
\textsf{\textbf{NLL ladder}} {4K:\,4.17 $\rightarrow$ 8K:\,4.60 $\rightarrow$ \textcolor{sntgt}{\textbf{16K:\,0.62}} $\rightarrow$ 32K:\,0.40 $\rightarrow$ 64K:\,0.40}\par
\textsf{\textbf{Check}} {The target word ``studying'' occurs neither in the band nor in the near region. ``Historian'' occurs once in the band and never in the near region. ``Studied'' occurs in the band and near region only in the sense of looking at a person (``I studied Sonny's well-dressed, bulky frame'').}
\end{needlebox}

\begin{needlebox}{8}{snform}{Word-form change}{Books (128K tier)}{$d=10{,}837$ \quad band $[8K, 16K)$}
\textsf{\textbf{Target}}\par{\color{sndark} \ldots{}or experience that is indispensable but not addictive. Workplaces, for example, can shut down at six---and with them work email accounts can be disabled between midnight and five the next morning. Games, like books with chapters, can be built with natural stopping points. Social media platforms can "\sntok{dem}\sntw{etricate}," \snshared{removing the numerical feedback} that makes them vehicles for damaging social comparison and chronic goal-setting. Children can}\par\smallskip
\textsf{\textbf{Distant evidence}}\par{\color{sndark}  a web developer, devised one of these clever tools. Grosser explains on his website:\,\,The Facebook interface is filled with numbers. These numbers, or metrics, measure and present our social value and activity, enumerating friends, likes, comments, and more. Facebook \snev{Demetricator} is a web browser add-on that \snshared{hides these metrics}. No longer is the focus on how many friends you have or on how much they like your status}\par\smallskip
\textsf{\textbf{Link}} {The band describes ``Facebook Demetricator'', a browser add-on that hides like and friend counts. The target uses the verb ``demetricate'' for the same idea.}\par
\textsf{\textbf{NLL ladder}} {4K:\,6.32 $\rightarrow$ 8K:\,6.53 $\rightarrow$ \textcolor{sntgt}{\textbf{16K:\,1.16}} $\rightarrow$ 32K:\,0.69 $\rightarrow$ 64K:\,0.89 $\rightarrow$ 128K:\,0.80}\par
\textsf{\textbf{Check}} {The target word ``demetricate'' occurs neither in the band nor in the near region. ``Demetric-'' occurs 7 times in the band and once in the front matter (a credits URL, d=100,513), never in the near region. Only the 8K$\rightarrow$16K step resolves it.}
\end{needlebox}

\begin{needlebox}{9}{snform}{Word-form change}{Common Crawl (64K tier)}{$d=19{,}090$ \quad band $[16K, 32K)$}
\textsf{\textbf{Target}}\par{\color{sndark} , which is very characteristic for someone "falling in disfavour" of this evil power. For example, in my opinion, it is not a coincidence at all, that the very centre of historic Wszewilki was in past erased from the map by the bulldogging action of the \snshared{railway line}. After all, this line \snshared{purposely} \sntok{dev}\sntw{iates} on the map in such a manner, that it bulldoggers the historic centre of the old Wsz}\par\smallskip
\textsf{\textbf{Distant evidence}}\par{\color{sndark} , it turns out that someone intentionally deformed this course, so that the railway bulldogged through the central square of old Wszewilki, and destroyed an old Catholic church together with various other buildings that used to stand there. If not this \snshared{purposeful} and \snev{forced deviation} from the straight path of this \snshared{railway line}, this line would in fact run beyond Wszewilki, some half a kilometre to east from}\par\smallskip
\textsf{\textbf{Link}} {The band describes the ``purposeful and forced deviation'' of a railway line from the straight path. The target says the line ``purposely deviates'': the noun becomes a verb.}\par
\textsf{\textbf{NLL ladder}} {4K:\,4.76 $\rightarrow$ 8K:\,4.87 $\rightarrow$ 16K:\,4.80 $\rightarrow$ \textcolor{sntgt}{\textbf{32K:\,1.42}} $\rightarrow$ 64K:\,1.33}\par
\textsf{\textbf{Check}} {The target word ``deviates'' occurs neither in the band nor in the near region. All four earlier forms of ``deviat-'' lie in the band.}
\end{needlebox}

\begin{needlebox}{10}{snverb}{Literal recurrence}{Books (128K tier)}{$d=65{,}668$ \quad band $[64K, \infty)$}
\textsf{\textbf{Target}}\par{\color{sndark} \ldots{}Katrina Blueprint\,\,Curtis Muhammad: \snshared{"convinced us that we had no} \sntok{caret}\sntw{akers}"\,\,\textgreater{} "Three Displaced New Orleans Residents Discuss Race and Hurricane Katrina," \_Democracy Now!}\par\smallskip
\textsf{\textbf{Distant evidence}}\par{\color{sndark}  for solidarity that moments of crisis so often intensify. But at the official level, it was the complete opposite. I'll always remember the words of Curtis Muhammad, a longtime New Orleans civil rights organizer, who said this experience \snev{"convinced us that we had no caretakers}."\,\,The way this abandonment played out was deeply unequal, and the divisions cleaved along lines of race and class. Many people were able to leave the}\par\smallskip
\textsf{\textbf{Link}} {A quotation in the body text returns, word for word, as a section heading.}\par
\textsf{\textbf{NLL ladder}} {4K:\,14.35 $\rightarrow$ 8K:\,14.38 $\rightarrow$ 16K:\,14.36 $\rightarrow$ 32K:\,13.99 $\rightarrow$ 64K:\,13.18 $\rightarrow$ \textcolor{sntgt}{\textbf{128K:\,0.01}}}\par
\textsf{\textbf{Check}} {Before the target, ``caretakers'' occurs once in the band and twice in the near region. The two near-region occurrences (d=35,029 and d=25,194) are in ``the original caretakers of the land''. The NLL stays above 13 nats until the band holding the quoted sentence is visible.}
\end{needlebox}

\begin{needlebox}{11}{snverb}{Literal recurrence}{arXiv (64K tier)}{$d=31{,}373$ \quad band $[16K, 32K)$}
\textsf{\textbf{Target}}\par{\color{sndark}  annulus process having 489 points, whereas lambda\_PS=295.2. In the right panel is a hard core process realisation having 188 points.\,\,[ex:ringprozess]\,\,Consider the process Xi \textasciitilde{} \sntok{pip}(beta,phi) with the interaction function\,\,phi(x}\par\smallskip
\textsf{\textbf{Distant evidence}}\par{\color{sndark}  two methods.\,\,The first one is the Poisson-saddlepoint approximation proposed in [baddeleynair12]. The authors replaced in [eq:lambda-pip] the Gibbs process Xi \textasciitilde{} \snev{pip}(beta,phi) by a Poisson process H\_lambda\_PS with intensity lambda\_PS such}\par\smallskip
\textsf{\textbf{Link}} {A paper-specific macro for a Gibbs process, \texttt{pip(beta, phi)}, is defined in a discussion of earlier approximations and reused in a later example.}\par
\textsf{\textbf{NLL ladder}} {4K:\,12.90 $\rightarrow$ 8K:\,12.98 $\rightarrow$ 16K:\,12.91 $\rightarrow$ \textcolor{sntgt}{\textbf{32K:\,0.14}} $\rightarrow$ 64K:\,0.03}\par
\textsf{\textbf{Check}} {Before the target, ``pip'' occurs twice in the band and not in the near region. Only the 16K$\rightarrow$32K step resolves it.}
\end{needlebox}

\end{document}